\documentclass[10pt]{article}

\usepackage[preprint]{tmlr}
\usepackage{graphicx}
\usepackage{booktabs}
\usepackage{amsmath,amssymb}
\usepackage{natbib}
\usepackage{hyperref}
\usepackage{xcolor}

\title{\hfill How Much Does Label Smoothing Help? \hfill\mbox{}}
\author{\name \hfill Harsh C. Parikh \hfill\mbox{}}
\date{}

\begin{document}
\maketitle

\begin{abstract}
Three claims about label smoothing, that it improves calibration, helps accuracy only on some architectures and makes teachers worse for distillation, rest mainly on one study \citep{muller2019label}. We tested them on CIFAR-10/100 in an independent implementation, under verdict rules locked before the first run (a self-recorded date) and deposited publicly only after the core analyses. Calibration replicates: expected calibration error (ECE) falls by $0.142$, against the original's $0.126$. Accuracy replicates only in part: over ten seeds the standard CIFAR ResNet-56, half the width of the network in the code the original cites, gains $+0.135$ points on CIFAR-100 (registered 90\% CI $[-0.17, +0.44]$), below the original's $+0.6$, though not significantly once its reported spread is allowed for, while our AlexNet on CIFAR-10 gains $+1.89$ where the original reported $-0.1$, a reversal confounded by recipe and by our AlexNet's departures from the original's. For distillation the registered rule returns replicated, but the three arms tie within seed noise, and the premise of a more accurate smoothed teacher is absent at our $\alpha{=}0.1$, below the original's teacher grid. In a post-hoc count over 14 clean configurations, smoothing at $\alpha{=}0.1$ raised ECE in the four with unsmoothed ECE below $0.06$, worsening well-calibrated models, and lowered it in the other ten, to between $0.014$ and $0.060$. The threshold comes from a line fitted to four of them; it passed five of six registered test cells but missed on a new architecture and fails under corruption. Post hoc, temperature scaling alone matched smoothing within seed noise on ResNet-56/CIFAR-100 and beat it on both CIFAR-10 cells we compared. Most of our baseline gap to the original is consistent with network design (exploratory). Code, per-run records and the protocol are released.
\end{abstract}

\section{Introduction}
Label smoothing \citep{szegedy2016rethinking} replaces one-hot targets with a mixture of the target and a uniform distribution, and has become a default: training libraries expose it as a standard option, and many widely used recipes include it. The most-cited account of its effects rests mainly on one study, \citet{muller2019label}, which reported that label smoothing improves calibration (C1), that its accuracy effect varies by architecture (C2), and that it silently degrades knowledge distillation \citep{hinton2015distilling} by erasing inter-class information from the teacher's logits (C3).

Practitioners rely on these claims, yet the distillation claim, the most surprising of the three, is supported in the original only by figures, and the two studies that have measured the calibration gain report different sizes for it. A first independent replication \citep{wagner2025rescience} reported the original's calibration and distillation directions, an AlexNet accuracy change of $+0.46$ (against the original's $-0.1$), and a larger ECE reduction, $0.154$ against the original's $0.126$. Neither study was pre-registered. We therefore ran a second independent replication, in PyTorch (the original used \texttt{tensor2tensor}), with verdict rules for each claim fixed before the first run (the public deposit came only after the core analyses; \S 3.1), and per-seed reporting throughout. Where the original and the prior replication disagree, our runs give a third measurement.

Our contributions are: (i) verdicts on C1--C3 (C3 as a three-way tie) under rules fixed before the first run (lock date self-recorded; first public deposit on 2026-11-14, after the core verdicts), with registered extensions whose deposits predate their analyses (items B to E, G and H) or their runs (items I and J; Table~\ref{tab:glossary} lists all labels); (ii) evidence that smoothing at $\alpha{=}0.1$ moves ECE into a narrow band, raising it in all four clean configurations we ran that were already well calibrated (unsmoothed ECE below $0.06$) and lowering it in all ten others (a post-hoc count; the split comes from a line fitted to four of the 14, and the pattern holds without them), with that line fixed before the registered tests, checked prospectively on new configurations and narrowly favoured over a constant rival, and the cells where it fails reported (\S 5.2); (iii) a pattern of accuracy effects across the two networks that runs opposite to the original's and holds within CIFAR-10, though not a clean architecture effect: the two networks also use different recipes, our AlexNet departs from the original's in input size and normalisation, and our ResNet-56 is half the width of the pre-activation network in the code the original cites (\S 3.2, \S 4.2); (iv) for distillation, an absent premise at the registered teacher smoothing level and no detected penalty, with, to our knowledge, the first numeric table for the original's Figure~5 configuration at teacher $\alpha \in \{0, 0.1\}$, which both the original and the prior replication left graphical (\S 4.3); (v) an analysis of how the calibration claim is measured: binning sensitivity, an analytic floor for the ECE estimator at these sample sizes, a dose-response sweep on a cell the original never reported, and a floor-corrected comparison with temperature scaling (\S 4.4, \S 4.5); (vi) a full artifact release: code, configurations, the complete run manifest including voided and superseded runs, logits and checkpoints for every package run, and anonymised copies of the three deposited protocol versions.

\section{The Original Study and the Claims Under Test}
Table~\ref{tab:claims} states the claims, the original's evidence, our verdict rules, and the verdicts. Two aspects of the original shaped our design. C3's evidence is graphical only, so a numeric replication is the first test of the claim beyond what can be read off a figure. The original's design is also asymmetric: it reports ResNet-56 results only on CIFAR-100 and AlexNet results only on CIFAR-10, leaving two cells of the $2 \times 2$ design unreported (its ResNet-56 distillation teachers are trained on CIFAR-10, but their accuracy is shown only graphically, in their Figure~5, and their calibration is not reported). \citet{wagner2025rescience} later measured the ResNet-56/CIFAR-10 cell, and our Phase~C measures it again as a clearly labelled extension so that all three studies can be compared on it. Phase~C never enters the verdicts on C1--C3. Label smoothing has also been studied as a defence against label noise \citep{lukasik2020label}; that literature is outside the three claims replicated here.

\begin{table}[t]
\centering
\small\setlength{\tabcolsep}{4pt}
\begin{tabular}{p{0.05\textwidth}p{0.23\textwidth}p{0.23\textwidth}p{0.21\textwidth}p{0.16\textwidth}}
\toprule
Claim & Statement & Original evidence & Verdict rule (summary) & Verdict \\
\midrule
C1 & Label smoothing improves calibration & ResNet-56/CIFAR-100: ECE $0.150 \rightarrow 0.024$ at $\alpha{=}0.05$ & Mean ECE at $\alpha{=}0.05$ below $\alpha{=}0$, sign consistent in $\geq 2$ of 3 seeds, delta within $[0.3\times, 3\times]$ of $0.126$ & Replicated (\S 4.1) \\
C2 & Accuracy effect is architecture-dependent & $+0.6$ pts ResNet-56/CIFAR-100 at $\alpha{=}0.1$; $-0.1$ AlexNet/CIFAR-10 & Sign-pattern match against the original's Table~2 across the two tested cells (CIFAR-100 gain $\approx +0.6 \pm$ seed noise; CIFAR-10 $\approx 0$); no single-number verdict. As applied (\S 4.2): a cell matches when the original's value lies inside our paired bootstrap 95\% interval (the seed-level t-intervals give the same matches) & Partially replicated (\S 4.2) \\
C3 & Label-smoothed teachers distil worse & Figure only (their Fig.~5): smoothed teachers are more accurate, yet their students are no better than direct-LS students; hard-teacher students beat direct-LS students & Ordering (hard-teacher students, $\gamma$-matched) $\geq$ (direct-LS students) $\geq$ (LS-teacher students), seed-noise ties allowed & Replicated by the rule, which cannot separate a penalty from no effect: means in the registered order, but a three-way tie within seed noise; premise absent at $\alpha{=}0.1$, below the original's teacher grid (\S 4.3) \\
\bottomrule
\end{tabular}
\caption{Claims under test, verdict rules, and outcomes. The full rules, including tolerance bands and seed counts, are in the pre-registration (Protocol \S 2, \S 4 and \S 5), whose self-recorded lock date is 2026-11-05, before the first run, and which was first deposited with a public timestamp on 2026-11-14, after the core verdicts (\S 3.1). $\gamma$ is the equivalent label-smoothing index of a teacher's output distribution (\S 3.5).}
\label{tab:claims}
\end{table}

\section{Method}
Table~\ref{tab:glossary} lists the labels used for runs and analyses throughout.

\begin{table}[t]
\centering
\footnotesize
\begin{tabular}{@{}p{0.13\textwidth}p{0.52\textwidth}p{0.29\textwidth}@{}}
\toprule
Label & What it is & Status (section) \\
\midrule
Phase A1 & ResNet-56 on CIFAR-100, $\alpha \in \{0, 0.05, 0.1\}$; claims C1 and C2 & Core, registered (\S 4.1, \S 4.2) \\
Phase A2r & AlexNet on CIFAR-10, $\alpha \in \{0, 0.1\}$, 200-epoch schedule; claim C2 (replaces the voided A2) & Core, Amendment 1 (\S 4.2) \\
Phase B & ResNet-56 teachers distilled into AlexNet students on CIFAR-10; claim C3 & Core, registered (\S 4.3) \\
Phase C & ResNet-56 on CIFAR-10, $\alpha \in \{0, 0.1\}$, a cell the original did not report & Core, never a verdict input (\S 4.4) \\
E1--E10 & Extensions: more seeds (E1, E4), the official test set (E2), extra distillation cells (E3), dose points (E5, E7--E9), students of $\alpha{=}0.05$ teachers (E7-stu), ResNet-110 (E6), AlexNet at the full schedule (E10-AL) & Exploratory, never a verdict input (\S 4) \\
Items A--H & Claim-strengthening package: anchor-gap screen (A), calibration-line test (B) and its corruption extension (G), distillation seeds (C), A1 at ten seeds (D), sharpened-teacher students and erasure (E, H), ECE-floor validation (F) & Registered, deposit v2; A and F analysed before it (\S 3.3) \\
Items I, J & Students of item E's teachers at $T = 1, 2, 3$ (I); three discriminating cells for the calibration line (J) & Registered, deposit v3, before any run (\S 4.3, \S 5.2) \\
Items K--N & More distillation seeds (K), two mid-range line cells (L), anchor-gap diagnostics (M), the wider network (N) & Exploratory, each logged before its runs (\S 4.3, \S 5) \\
Item S & Analyses on saved logits; no runs of its own & Exploratory (\S 3.3) \\
DIAG & Single-configuration diagnostics: clip 3.0, weight decay in the loss, training on all 50k images & Diagnostic, no verdict (\S 5.1) \\
v1, v2, v3 & The three deposited protocol versions (2026-11-14, 2026-11-18, 2026-11-25) & \S 3.1 \\
Amendments 1--3 & AlexNet optimiser; cross-fitted temperature scaling; items I and J & \S 3.3 \\
\bottomrule
\end{tabular}
\caption{Labels used for runs and analyses. Core runs follow the protocol locked before the first run (a self-recorded date); registered items were deposited before their analyses (v2; items A and F excepted) or their runs (v3); exploratory runs were logged before they ran but never deposited.}
\label{tab:glossary}
\end{table}

\subsection{Pre-registration and verdict rules}
The protocol's header records its lock on 2026-11-05, ``before any Phase A results were examined'', and its 2026-11-09 entries state that no runs existed then. It fixes the claims, the design, the measurements, and the verdict rules summarised in Table~\ref{tab:claims}. Verdicts are computed on the core runs (seeds 0--2; the Phase~B teachers use seeds 0--1). Extension seeds are reported beside them and never change a verdict. Every later change is an amendment recorded in a timestamped deviation log, released with the supplement; the amendments that affect interpretation (the AlexNet optimiser, \S 3.3, and cross-fitted temperature scaling, \S 4.5) are also described in the text where they matter.

The lock date is our own record, and the first run was made on 2026-11-10. Three dated entries were added between the lock and the first run (two on 2026-11-09 and one on 2026-11-10), covering framing corrections from a literature check, the committed temperature-scaling comparison, the mutual-information arm, and the extension ladder; each states that it changes no verdict rule. The protocol was first deposited with a public timestamp on 2026-11-14, after the core runs had finished and their verdicts had been computed, so for the core verdict rules the deposit fixes the text but not the date it was written. Two amendments were deposited as later versions of the same record: the claim-strengthening amendment (items A to H; v2, 2026-11-18), before the analyses of items B, C, D, E, G and H and after those of items A and F, and the amendment for items I and J (v3, 2026-11-25), before any run under it. Anonymised copies of all three deposited versions are in the supplement. Appendix~\ref{app:prov} gives the full timeline and, for each run family, when its rule was fixed, deposited, run and first seen. All dates and times are Pacific time.

\subsection{Design and recipes}
All phases use one data split: a fixed permutation of the CIFAR training set \citep{krizhevsky2009learning} (generator seed 12345) gives 40k training and 10k held-out images. Every headline metric is computed on the held-out 10k. The official test set appears only in rows labelled secondary and in one fenced diagnostic (Appendix~F), never in a verdict. Recipes are transcribed from the original's appendix. Phase~A1 trains ResNet-56 on CIFAR-100 at $\alpha \in \{0, 0.05, 0.1\}$ with the original's recipe verbatim, including the $\mathrm{CE}\times 3$ loss scaling and gradient clipping at 1.0. Our ResNet-56 follows the CIFAR design of \citet{he2016deep}, with stage widths 16, 32 and 64; the code that the original's appendix cites builds a pre-activation network of the same depth at twice those widths (\S 5.1). The registered cells therefore use the narrower network, and item N (\S 3.3) runs the wider design outside the verdict rules. Phase~A2 trains AlexNet on CIFAR-10 (the original's ``AlexNet'' is the TensorFlow CIFAR-10 tutorial network, not the ImageNet AlexNet \citep{krizhevsky2012imagenet}; we implement that network) at $\alpha \in \{0, 0.1\}$ under a pre-registered shortened schedule of 200 epochs (the original's appendix specifies 390k iterations; the shortening is a registered deviation, and \S 4.2 revisits the cell at the full schedule as a post-hoc extension). Two other differences from the tutorial network are recorded: inputs are $32 \times 32$ with pad-and-crop augmentation instead of the tutorial's $24 \times 24$ crops, also a registered deviation, and our local response normalisation, written in PyTorch's convention, is nine times weaker than the tutorial's; the protocol log noted this before the AlexNet reruns, and it was left unchanged. The arm also uses three seeds instead of the original's five (a registered deviation); the input size and the weaker normalisation may contribute to our lower AlexNet baseline ($83.66$, and $84.37$ at full length, against $86.8$), which we did not test. Phase~B distils ResNet-56 teachers (CIFAR-10, $\alpha \in \{0, 0.1\}$) into AlexNet students at $\beta{=}1$ (the student's loss uses the teacher's outputs only, with no weight on the true labels) over a temperature grid; the student minimises $3\times$ the cross-entropy between the teacher's softmax at temperature $T$ and its own softmax at $T{=}1$, so the student itself is not tempered. Phase~C, the extension cell, trains ResNet-56 on CIFAR-10 with the A1 recipe, core arms $\alpha \in \{0, 0.1\}$. The core matrix is 37 runs. The core manifest, which also lists extension, diagnostic, voided and superseded runs, has 130 rows; the registered packages of \S 3.3 add 83 more, and the exploratory runs 71, for 284 in all.

\subsection{Amendments and deviations}
Three changes to the core design matter. (1) \emph{Optimiser} (Amendment 1). The AlexNet optimiser in our registered specification (learning rate 0.1 with Nesterov momentum 0.9 on the $\times 3$ loss) diverged to chance on all six runs and their three reruns; those rows stay in the manifest, marked \texttt{VOID-SPEC-OPTIMISER}. Probe runs ruled out the local response normalisation and the schedule length as causes. The Nesterov momentum was our specification error, since the original's appendix states plain SGD; the AlexNet arms were rerun with plain SGD under an amendment adopted before any student run existed; we refer to the rerun arm as A2r. (2) \emph{Temperature scaling} (Amendment 2). The as-specified temperature fit used a slice of the training data that was never excluded from training, so its fitted temperatures are invalid; we keep it in the record as a disclosed flaw and use cross-fitted scaling on the held-out set instead (\S 4.5). This departs from the protocol's 2026-11-09 entry, which excluded fitting on the held-out set; cross-fitting evaluates each half with a temperature fitted on the other half. (3) \emph{Anchor rerun.} The anchor for A1 at $\alpha{=}0$ (the original's $72.1 \pm 0.3$, band $72 \pm 1.5$), fixed together with a rerun-once rule in our execution guideline before the first run but not part of the deposited protocol text, was missed by all three seeds; the rerun-once rule fired per seed, the reruns were kept and flagged, and the gap is analysed in \S 5.1. We also skipped a pre-registered mutual-information arm under its own drop gate, logged before any of its results existed, because we could not match the original's estimator unambiguously.

A further registered amendment adds a package of eight items (A to H) that test the readings this paper gives: an anchor-gap screen (item A, \S 5.1), a prospective test of the calibration relation of \S 5.2 (item B) with a corruption extension (item G), added distillation seeds (item C, \S 4.3), an accuracy equivalence test at ten seeds (item D, \S 4.2), sharpened-teacher students and a wrong-class erasure measurement (items E and H, \S 4.3), and a validation of the ECE floor formula (item F, Appendix~B). The package was deposited as a new version of the protocol record (v2) on 2026-11-18. The deposit text states that items B, C, D, E, G and H had not been analysed when it was made, and it fixes their interpretation readings; items A and F had been run and analysed earlier that day under texts fixed before their runs, so the deposit does not predate their analyses. The deposit text also records that item F's analysis used item D's five $\alpha{=}0$ runs (seeds 5--9) and that some item E student results had been recorded, both before it was made; those first-execution runs no longer exist. The package was executed three times, because hardware losses ended the first two executions partway; the runs of record, the discrepancy checks and their outcomes are in Appendix~\ref{app:prov}.

A later registered amendment (Amendment 3, items I and J) completes the temperature set of \S 4.3 from item E's retrained teachers (item I) and runs the line-versus-rival discrimination cells of \S 5.2 (item J). It was deposited as a new version of the protocol record (v3) on 2026-11-25, before any run under it existed; its predictions, windows and decision rules are fixed in the deposited text. Throughout, Amendments 1 and 2 are entries in the protocol's own decision log, deposited with it as v1; the claim-strengthening amendment for items A to H is deposit v2, and Amendment 3, for items I and J, is deposit v3.

After the registered packages were complete, we ran exploratory runs without a further deposit: items K to N, and a completion of the 50k diagnostic. For each one, the design and decision rule went into the deviation log before any of its runs existed. None of them can change a registered verdict or outcome word, and we label them exploratory wherever they appear. Item K repeats item C's distillation design at eight more seeds (\S 4.3). Item L adds two clean cells in the middle of the calibration line's range (\S 5.2). Items M and N look for the source of the anchor gap (\S 5.1), and item N also gives one more calibration cell (\S 5.2). Item M was revised once after its first run had started, cancelling two runs before they began and adding three, and item N was added after it; Appendix~\ref{app:prov} gives the reasons. Three further analyses (item S) use only saved logits: the C1 contrast under two other calibration estimators (\S 4.1), reliability diagrams for the registered packages' conditions (Appendix~H, Figure~\ref{fig:reliability-all}), and a floored variant of the calibration line, chosen after item J's results were known (Appendix~\ref{app:explor}). These three, like the $\gamma$-curve quadratic check (\S 4.3) and the descriptive counts and rank correlation of \S 4.2 and \S 5.2, were done first and logged afterwards (Table~\ref{tab:prov}). One more, the comparison of smoothing with temperature scaling on item D's released logits (\S 5.2), was logged before it was run.
\subsection{Hardware and software}
All runs use our own PyTorch implementation, each on one NVIDIA A100 80GB GPU (PyTorch 2.15 with CUDA 13.2, Python 3.12; the package executions used replacement machines of the same type and software), in fp32 with TF32 off. The 37 core runs took 15.75 h of wall-clock time in total, summed over runs (18.71 h including the voided and superseded runs). The registered and exploratory packages ran up to three runs at a time on the same GPU (four while item M's revised runs used an additional worker), so their wall times are not comparable with the core runs'; the 154 package runs (items A to N, plus the two exploratory runs that complete the 50k diagnostic) sum to 141.9 h (items I and J: 23.7 h). Runs are not bit-reproducible (\texttt{cudnn.benchmark} was enabled); all inference is from saved checkpoints under fixed evaluation code, and headline numbers are means over seeds with their spread (item A and some diagnostics are single runs, labelled as such).

\subsection{Measurements}
The primary calibration metric is 15-bin equal-width expected calibration error (ECE-15) on the held-out 10k, matching the original; the choice of binning changes measured ECE \citep{nixon2019}. Sensitivity analyses use 10-bin, 20-bin, and adaptive-bin ECE. Binning-based ECE is biased for calibrated models \citep{kumar2019verified}. We also report negative log-likelihood (NLL) and Brier score (with its reliability/resolution decomposition), per-seed accuracy, and paired per-seed deltas across $\alpha$ arms. Intervals are paired bootstrap over held-out items ($R = 10000$, seed 20261110). They resample the held-out images with the trained models fixed, so they measure evaluation noise and not variation across training seeds; for the headline contrasts we also give 95\% t-intervals over paired per-seed differences, which measure the latter. For the ResNet-56 accuracy cell we add, after the core result was known (\S 4.2), a two one-sided tests (TOST) equivalence test \citep{lakens2017} at margin $\pm 0.6$ points, the original's claimed gain, over the five available seeds (core seeds plus the E1 extension seeds 3--4). We chose the margin as the gain under test, so passing means only that the effect is smaller than the gain the original reported, not that it is zero; the margin does not allow for the uncertainty in the original's own estimate ($72.1 \pm 0.3$ against $72.7 \pm 0.3$). Distillation conditions are summarised by the teacher's $\gamma$, the equivalent label-smoothing index of its output distribution, computed on the training split; each student is assigned its teacher's $\gamma$ at the distillation temperature $T$.

\section{Results}
\subsection{C1: Calibration (Phase A1)}
\begin{table}[h]
\centering
\small
\begin{tabular}{llcccc}
\toprule
Model / dataset & $\alpha$ & Accuracy (mean $\pm$ sd) & ECE-15 & NLL & Brier \\
\midrule
ResNet-56 / CIFAR-100 & 0 & $68.09 \pm 0.34$ & $0.1974 \pm 0.0035$ & $1.834 \pm 0.031$ & $0.5065 \pm 0.0076$ \\
 & 0.05 & $68.10 \pm 0.35$ & $0.0554 \pm 0.0011$ & $1.349 \pm 0.015$ & $0.4475 \pm 0.0021$ \\
 & 0.1 & $68.34 \pm 0.54$ & $0.0192 \pm 0.0031$ & $1.356 \pm 0.009$ & $0.4420 \pm 0.0027$ \\
AlexNet / CIFAR-10 (A2r) & 0 & $83.66 \pm 0.53$ & $0.0462 \pm 0.0046$ & $0.5087 \pm 0.0125$ & $0.2360 \pm 0.0063$ \\
 & 0.1 & $85.55 \pm 0.25$ & $0.0675 \pm 0.0041$ & $0.4877 \pm 0.0056$ & $0.2126 \pm 0.0027$ \\
\bottomrule
\end{tabular}
\caption{Phase A: accuracy and calibration per arm, core seeds 0--2, held-out 10k. Per-seed values are in the supplement manifest.}
\label{tab:phaseA}
\end{table}

\begin{figure}[t]
\centering
\includegraphics[width=0.5\textwidth]{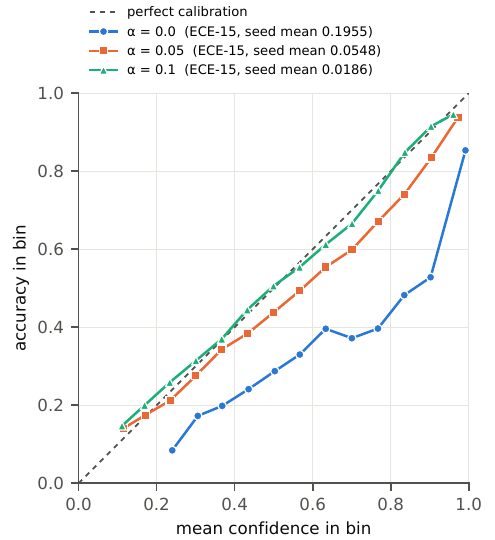}
\caption{Reliability diagrams for ResNet-56 on CIFAR-100 under the A1 specification at $\alpha = 0$, $0.05$ and $0.1$. Each curve pools the held-out predictions of item D's five seeds (seeds 5 to 9, 50,000 predictions per $\alpha$); these are not the core seeds behind the C1 verdict. Bins with fewer than 30 predictions per seed (150 pooled) are not drawn, the rule of Figure~\ref{fig:reliability-all}. Legend values are seed-mean ECE-15.}
\label{fig:reliability}
\end{figure}

Per-seed ECE-15 at $\alpha{=}0$ (Table~\ref{tab:phaseA}) was $0.1937 / 0.1980 / 0.2006$, falling at $\alpha{=}0.05$ to $0.0552 / 0.0566 / 0.0545$: per-seed deltas $-0.1385 / -0.1414 / -0.1461$, mean $\Delta = -0.1420$, paired bootstrap 95\% CI $[-0.1466, -0.1359]$ (95\% t-interval over seeds $[-0.152, -0.132]$). The sign is consistent in 3 of 3 seeds and $|\Delta| = 0.1420$ is $1.13\times$ the original's $0.126$, inside the pre-registered $[0.038, 0.378]$ band. \textbf{Verdict: C1 replicated.} The registered band is wide (a ten-fold range); the informative comparison is the magnitude itself, $0.142$ against the original's $0.126$ and the prior replication's $0.154$ (Table~\ref{tab:threestudy}). Two caveats apply. Our absolute levels are higher than the original's at both settings ($0.197$ vs $0.150$ at $\alpha{=}0$; $0.055$ vs $0.024$ at $\alpha{=}0.05$) and close to the prior replication's ($0.207$ and $0.053$). The two independent reimplementations, on different networks (\S 5.1), agree with each other and not with the original. The difference in network design is an unlikely explanation. The code the original cites builds the same kind of network as the prior replication's (\S 5.1), and that design trained in our implementation (item N) starts at ECE $0.207$, the prior replication's value, not the original's $0.150$. One possible reading, which we cannot test without the original's runs, is that its TensorFlow pipeline gave systematically lower ECE at both settings; that would account for its lower ECE at $\alpha{=}0.05$ without any larger effect of smoothing (its $\Delta$, $0.126$, is smaller than ours). The contrast also does not depend on binning: $\Delta$ECE is $\approx -0.142$ under 10-bin, 15-bin, 20-bin, and adaptive binning alike (Appendix~E). At $\alpha{=}0$ every bin is overconfident, so all four binnings return the same value (the absolute gap between mean confidence and accuracy); the check therefore tests only the $\alpha{=}0.05$ arm, whose four estimates span $0.0550$ to $0.0554$. Extending A1 to five seeds (extension E1) leaves the result unchanged: ECE $0.1963 \rightarrow 0.0536$, $\Delta = -0.143$, and the depth-generality arm (ResNet-110, extension E6, two seeds) shows the same effect, $\Delta$ECE $-0.122$ and $-0.134$. The contrast also survives a change of estimator (exploratory, on item D's seeds 5 to 9, Table~\ref{tab:estimators}). By the registered plug-in ECE-15 the contrast on those seeds is $-0.141$ (95\% t-interval over seeds $[-0.153, -0.129]$). Subtracting each run's own Monte Carlo floor, the expected plug-in ECE of a perfectly calibrated model with the same confidences, gives $-0.144$ ($[-0.156, -0.132]$). The floors are small: $0.0072$ at $\alpha{=}0$ and $0.0105$ at $\alpha{=}0.05$. The debiased calibration error of \citet{kumar2019verified}, on its own scale, gives $-0.173$ ($[-0.183, -0.163]$). All three intervals lie far from zero, so C1 does not rest on the plug-in estimator's bias. Figure~\ref{fig:reliability} shows reliability diagrams for item D's five additional seeds of this configuration. Table~\ref{tab:threestudy} collects the three-study comparison for this cell.

\begin{table}[h]
\centering
\small
\begin{tabular}{p{0.20\textwidth}p{0.22\textwidth}p{0.24\textwidth}p{0.20\textwidth}}
\toprule
ResNet-56 / CIFAR-100 & Original & Prior replication & This study \\
\midrule
Split membership (40k / 10k) & not stated & first 40k / last 10k (code) & seeded permutation \\
Network & pre-activation, widths 32/64/128, $7{\times}7$ stem (\texttt{tensor2tensor} code cited in its appendix) & pre-activation, widths 32/64/128, $7{\times}7$ stem, 3.42M parameters (code) & CIFAR ResNet-56, 0.86M parameters \\
Accuracy, $\alpha{=}0$ & $72.1 \pm 0.3$ & $71.61$ & $68.09 \pm 0.34$ \\
ECE-15, $\alpha{=}0$ & $0.150$ & $0.207$ & $0.1974$ \\
ECE-15, $\alpha{=}0.05$ & $0.024$ & $0.053$ & $0.0554$ \\
$\Delta$ECE ($\alpha{=}0.05$ minus $\alpha{=}0$) & $-0.126$ & $-0.154$ & $-0.1420$ [$-0.1466$, $-0.1359$] \\
\bottomrule
\end{tabular}
\caption{The three-study comparison for the C1 cell. Original values from \citet[Tables~2 and~3]{muller2019label}; prior-replication values from \citet[Tables~2 and~3]{wagner2025rescience}. This study: core seeds 0--2 on the held-out 10k; the interval is the paired bootstrap 95\% CI. All three train on 40k images of the CIFAR-100 training set and report on the other 10k. The original does not state which images; the prior replication's code takes the first 40k and the last 10k in file order; this study uses a permutation with a fixed seed (12345). On our recipe, the prior replication's split alone changes seed-0 top-1 from $68.24$ to $67.96$ (item M; scored on that split's held-out images), whereas its network accounts for $92\%$ of the accuracy gap between the replications (item N, \S 5.1). The original's network entry describes the code its appendix cites, read in that code's current version (\S 5.1).}
\label{tab:threestudy}
\end{table}

\subsection{C2: Accuracy (Phase A)}
The original's Table~2 reports $+0.6$ points on ResNet-56/CIFAR-100 at $\alpha{=}0.1$ and $-0.1$ on AlexNet/CIFAR-10. On ResNet-56 the core seeds cannot separate the original's gain from zero: at the tested cell, $\alpha{=}0.1$, the paired delta is $+0.25$ [$-0.25, +0.77$] (95\% t-interval over seeds $[-1.54, +2.05]$), the original's sign, with both zero and the original's $+0.6$ inside the interval; at $\alpha{=}0.05$ it is $+0.01$ [$-0.50, +0.52$]. Under the registered sign-pattern rule this cell counts as a match, because the original's $+0.6$ lies inside the interval. With five seeds, a TOST settles the $\alpha{=}0.05$ cell: delta $+0.13$, 90\% CI $[-0.24, +0.50]$, $p = 0.023$, so the effect is smaller than $+0.6$. At $\alpha{=}0.1$ equivalence is narrowly missed ($+0.22$, 90\% CI $[-0.17, +0.61]$, $p = 0.054$). Neither equivalence test was part of the protocol as locked. The five-seed test was added on 2026-11-10, after the core accuracy contrasts had been seen; the ten-seed test below was registered on 2026-11-18, after this near-miss, and computed once, when all ten seeds existed. Both use Welch's unpaired test, the implementation written for the five-seed analysis, which the ten-seed item's deposited text fixes before its runs of record. A paired test on the same seeds reaches the same conclusions at five seeds ($p = 0.007$ and $0.088$) and at ten ($p = 0.006$ and $0.005$). Because the ten-seed test is a second look at overlapping seeds after the five-seed near-miss, we note that both ten-seed results also pass at a two-look Bonferroni level of $0.025$ ($p_{\mathrm{TOST}} = 0.003$ and $0.008$).

A registered extension (item D) adds five further A1 seeds (seeds 5 to 9) and recomputes the equivalence test once, at ten seeds, by the registered Welch (unpaired) procedure, which the five-seed test also used. At ten seeds both contrasts pass at the $\pm 0.6$ margin, so both effects are smaller than $+0.6$: $\alpha{=}0.05$ minus $\alpha{=}0$ is $-0.07$ (90\% CI $[-0.36, +0.22]$, $p_{\mathrm{TOST}} = 0.003$) and $\alpha{=}0.1$ minus $\alpha{=}0$ is $+0.135$ (90\% CI $[-0.17, +0.44]$, $p_{\mathrm{TOST}} = 0.008$). The near-miss at $\alpha{=}0.1$ in the five-seed test goes away with more seeds, and the ten-seed interval at $\alpha{=}0.1$ excludes the original's $+0.6$ (upper bound $+0.44$). The 95\% Welch interval, $[-0.23, +0.50]$, excludes it too. Both treat the original's $+0.6$ as fixed; allowing for the original's own spread ($\pm 0.3$ on each accuracy in its Table~2), the difference between the two studies' gains is not significant at the 5\% level, whether that spread is a standard deviation (assuming five runs per arm; $p = 0.07$) or a standard error ($p = 0.31$), treating the original's two arms as independent (post hoc; deviation log, 2026-12-16 23:49). On AlexNet, under the registered shortened schedule, smoothing \emph{helps}: $+1.89$ points [$1.51, 2.28$] (over seeds $[+0.65, +3.14]$), against the original's $-0.1$, a clear gain where the original reported none; the prior replication reported $+0.46$ on this cell. Extending A2r to five seeds (extension E4-A2, seeds 3 and 4) does not change the direction: the $\alpha{=}0.1$ accuracy gain averages $+1.62$ points (per seed $+2.45$, $+1.75$, $+1.48$, $+0.94$ and $+1.50$, positive on all five), and ECE-15 rises by $0.024$ on average. Our AlexNet baseline is below the original's ($83.66$ under the shortened schedule and $84.37$ at full length, against $86.8$), so this cell compares effects, not levels. \textbf{Verdict: C2 partially replicated} (the ResNet-56 cell matches the original's sign pattern on the core seeds, though more seeds show a gain smaller than $+0.6$; the AlexNet cell shows a clear gain where the original reports none). In our runs the accuracy effect also differs between the two networks, but in the reverse arrangement, and the contrast holds within one dataset; because the two networks use different recipes, the contrast is between pairs of network and recipe, not a clean architecture effect. On CIFAR-10, smoothing gains $+1.62$ points on AlexNet (five seeds, 95\% t-interval $[+0.94, +2.30]$, positive on all five) and changes ResNet-56 by $-0.17$ (five seeds, Phase~C with E4-C, $[-0.43, +0.09]$; an extension outside the verdict). On CIFAR-100, ResNet-56 gains $+0.135$ over ten seeds (90\% CI $[-0.17, +0.44]$).

One diagnostic points the other way on ResNet-56. Trained on the full 50k and scored on the official test set (DIAG-50K, Appendix~F, outside the verdict rules), $\alpha{=}0.05$ beats $\alpha{=}0$ on all three seeds, by $+0.66$ on average (95\% t-interval over seeds $[+0.42, +0.89]$; $70.49$ against $69.83$). That is close to the gain the original reported at $\alpha{=}0.1$. Completed at $\alpha{=}0.1$ after the registered packages (exploratory, \S 3.3), it gives $+0.68$ ($[+0.13, +1.22]$; $70.51$ against $69.83$), again positive on every seed. It differs from the registered cell in training-set size, evaluation set and seed count, so it cannot enter the verdict; we report it so that both results are in front of the reader. The two results need not conflict. At $\alpha{=}0.1$ the ten-seed 90\% Welch interval on the 40k split's held-out images, $[-0.17, +0.44]$, and the 50k 95\% paired interval on the test set, $[+0.13, +1.22]$, overlap between $+0.13$ and $+0.44$ (the two intervals are at different levels; the conclusion holds at either). So a small positive gain fits both, and only the 40k split's equivalence test rules out a gain as large as the original's $+0.6$. The 40k models scored on the same official test set gain only $+0.18$ ($\alpha{=}0.05$) and $+0.13$ ($\alpha{=}0.1$), so the larger 50k gain does not come from the evaluation set and is consistent with the larger training set. Item N's network gains $+0.83$ from a $71.31$ baseline (\S 5.1), and the 50k diagnostic $+0.68$ from $69.83$. Across the nine CIFAR-100 configurations we trained at $\alpha \in \{0, 0.1\}$ (the A1 specification over its ten seeds, items B1, B3, J1, J2, J3, L1 and N, and DIAG-50K on the test set; top-1, descriptive), the rank correlation between baseline accuracy and gain is weak (Spearman $\rho = 0.30$, $n = 9$) and rests on the two higher-baseline settings; without them it is negative ($\rho = -0.50$, $n = 7$): item L1 gains $+0.61$ from $64.85$, and item J3 loses $0.38$ from $68.75$. Our data therefore neither show nor exclude a gain that grows with the baseline, and whether the original's $+0.6$ depends on its network or its higher baseline remains open.

\paragraph{The AlexNet cell at full schedule (post-hoc extension E10-AL).} Because the AlexNet gain is in the cell whose schedule we shortened, we reran AlexNet exactly as in A2r but at the original's full schedule (390k iterations, learning rate $\times 0.1$ at 130k and 260k). The gain persists: $\alpha{=}0$ scores $84.37 \pm 0.32$ and $\alpha{=}0.1$ scores $85.71 \pm 0.11$, paired $\Delta = +1.34$ [$0.94, 1.75$] (95\% t-interval over seeds $[+0.82, +1.86]$), positive on all three seeds ($+1.16$, $+1.57$, $+1.29$). The shortening therefore does not explain the gain. The schedule does change the direction of the calibration effect: smoothing raises AlexNet ECE under the shortened schedule ($\Delta$ECE $+0.0213$ [$0.0132, 0.0292$]) and lowers it at full length ($\Delta$ECE $-0.0353$ [$-0.0407, -0.0265$]); the schedule difference is $-0.0566$ [$-0.0609, -0.0486$], with no bootstrap draw at or above zero. The training fit shows why (Appendix~D): the full-schedule baseline is far more overfit (train accuracy $96.0\%$, train-to-held-out gap $+11.7$ points, Brier reliability $0.0175$) than the shortened one ($91.2\%$, $+7.6$, $0.0094$), and smoothing overshoots into underconfidence under both schedules (signed confidence-minus-accuracy gap $+0.046 \rightarrow -0.068$ shortened, $+0.084 \rightarrow -0.048$ full length), so ECE falls only at full length, where the baseline's overconfidence exceeds the overshoot; NLL and Brier improve under both. This mirrors C1: on clean data, the sign of smoothing's effect on ECE follows the baseline's calibration in ResNet-56, ResNet-110 and AlexNet, and is consistent with the single cell of the wider pre-activation network (item N).

As a secondary check, the official test set (extension E2; forward passes only, never a verdict input) agrees with the held-out results on both Phase~A cells: A1 $\Delta$ECE is $-0.1435$ against $-0.1420$ held out, negative on every seed ($-0.1435$ uses the kept reruns for the $\alpha{=}0$ rows; with the superseded original rows it would be $-0.1386$; on the held-out images the superseded rows give C1 $\Delta = -0.1406$ and an $\alpha{=}0.1$ accuracy gain of $+0.16$, against $-0.1420$ and $+0.25$), the A2r accuracy gain is $+1.39$ points, positive on every seed, and the A1 accuracy gain at $\alpha{=}0.1$ is $+0.13$ ($+0.29$, $0.00$, $+0.10$ per seed), close to the ten-seed held-out estimate ($+0.135$).

\subsection{C3: Distillation (Phase B)}
Teachers: the hard teacher scores $92.98$ (seeds $92.96 / 93.00$) with $\gamma(1) \approx 0.0002$; the smoothed teacher scores $92.82$ ($92.88 / 92.77$) with $\gamma(1) \approx 0.0996$ (mean of the two teachers). The $\gamma$-matched hard-teacher arm is $T{=}4$ (mean $\gamma = 0.080$, the hard-teacher condition closest to the smoothed teacher's $0.0996$; it is also the best hard-teacher temperature, Table~\ref{tab:fig5}); its students score $85.67 \pm 0.47$; direct label-smoothing students (A2r, $\alpha{=}0.1$, no teacher) score $85.55 \pm 0.25$; students of the smoothed teacher at $T{=}1$ score $85.43 \pm 0.63$. The pre-registered ordering therefore reads $85.67 \geq 85.55 \geq 85.43$ numerically, but the adjacent gaps of $0.12$ and $0.13$ points are well within seed noise (standard deviations $0.25$ to $0.63$), so the three arms are tied. The tie still tells us something. Over seeds, the paired 95\% t-intervals for the two adjacent gaps are $[-0.72, +0.96]$ (hard-teacher minus direct-LS students) and $[-1.44, +1.69]$ (direct-LS minus smoothed-teacher students), so at three seeds only a gap larger than about $0.8$ to $1.6$ points would have been resolved; items C and K below test smaller gaps. Two of the three student seeds share teacher seed 0 (student seed $s$ uses teacher seed $s \bmod 2$), so these intervals sample teacher variation only twice. The claim also assumes that the smoothed teacher is the more accurate one. In our runs, at $\alpha{=}0.1$, it is not ($92.82$ vs $92.98$), so the situation the claim describes, a better teacher producing worse students, never comes up. The original's teachers span $\alpha = 0$ to $0.75$ in steps of $0.15$, with teacher accuracy rising up to about $\alpha = 0.6$; our registered $\alpha{=}0.1$ lies below its first non-zero level, so the absent premise says nothing about the larger values at which the original reports a more accurate teacher. \textbf{Verdict: C3 replicated}: the means fall in the registered order, so the rule returns replicated, but the gaps are within seed noise, a three-way tie, so here the rule cannot tell a penalty from no effect. Our first verdict of record read ``not replicated as stated''; it rested on the three-way tie, which the rule's tie clause admits, and on the absent premise, which the rule does not test; we replaced it with the rule's outcome after the core and extension results were known (Appendix~\ref{app:prov} gives the dates). Our reading is that no penalty is detected and the claim's premise is absent at the registered teacher smoothing level ($\alpha{=}0.1$; over twelve seed pairs the smoothed teacher averages $0.09$ points below the hard teacher). Two other parts of the original's picture do replicate: student accuracy rises and then falls with teacher temperature, and distilled students beat the hard-label baseline ($85.67$ against $83.66$ on the core seeds; over item K's twelve seeds the $T{=}4$ students average $85.50 \pm 0.56$, against $83.72$ for the five hard-label seeds). A third part does not: in the original, students of the hard teacher beat the direct label-smoothing students at every temperature, whereas here only $T{=}4$ does ($85.67$ against $85.55$); the other six temperatures score $79.48$ to $85.22$.

A registered extension (item C) adds two further teacher seeds (seeds 2 and 3) and their paired students, doubling the paired-seed count to four, and asks whether the tie resolves. The premise is absent on average in the new teachers as well (smoothed $92.57$ and $92.84$ against hard $92.73$ and $92.80$; at seed 3 the smoothed teacher is ahead by $0.04$). Over the four paired seeds the arm means are: hard-teacher students at $T{=}4$, $85.61 \pm 0.40$; hard-teacher students at $T{=}1$, $84.27 \pm 0.71$; smoothed-teacher students at $T{=}1$, $85.24 \pm 0.31$; direct label-smoothing students, $85.31 \pm 0.52$. Paired equivalence tests at the $\pm 0.6$ margin return inconclusive on both contrasts: hard-$T{=}4$ minus smoothed-$T{=}1$ is $+0.37$ with 90\% CI $[-0.46, +1.19]$, and direct-LS minus smoothed-$T{=}1$ is $+0.08$ with 90\% CI $[-0.64, +0.79]$. With four paired seeds the 90\% intervals have half-widths $0.82$ and $0.71$, wider than the $\pm 0.6$ margin, so the extension can neither show equivalence nor separate the arms. This is a statement about power and leaves the C3 verdict, which rests on the core seeds, unchanged; what the extension adds is a measure of how little a four-seed version of this design can resolve.

An exploratory extension (item K, \S 3.3) runs the same design at eight more seeds (4 to 11), for twelve paired seeds in all. The arm means are $85.50 \pm 0.56$ for hard-teacher students at $T{=}4$, $83.79 \pm 0.61$ for hard-teacher students at $T{=}1$, $85.29 \pm 0.45$ for smoothed-teacher students at $T{=}1$, and $85.39 \pm 0.51$ for direct label-smoothing students. At twelve seeds both contrasts pass the equivalence test at the $\pm 0.6$ margin: hard-$T{=}4$ minus smoothed-$T{=}1$ is $+0.215$ (paired, 90\% CI $[-0.163, +0.593]$, $p_{\mathrm{TOST}} = 0.047$), and direct-LS minus smoothed-$T{=}1$ is $+0.100$ ($[-0.211, +0.411]$, $p_{\mathrm{TOST}} = 0.007$). The first passes narrowly: its upper bound is $0.007$ inside the margin. The premise stays absent. The smoothed teacher is the more accurate one at three of the twelve seeds (seeds 3, 4 and 6, by $0.04$, $0.01$ and $0.34$ points), and no same-seed teacher pair in the twelve-seed design differs by more than $0.34$ points. At the same temperature ($T{=}1$), students of the smoothed teacher beat students of the hard teacher by $+1.50$ points over twelve paired seeds (95\% t-interval $[+1.05, +1.95]$, positive at 11 of 12 seeds), as the hard-teacher $\gamma$ curve predicts for the smoothed teacher's higher $\gamma$. Item K is exploratory and extends item C's four seeds after item C was inconclusive, so that narrow pass is not an error-controlled equivalence result. The registered verdict rests on the core seeds and does not change.

\begin{table}[h]
\centering
\footnotesize\setlength{\tabcolsep}{3pt}
\begin{tabular}{lccccccc}
\toprule
Teacher temperature $T$ & 1 & 2 & 3 & 4 & 8 & 12 & 16 \\
\midrule
Hard-teacher students & $84.44 \pm 0.69^\dagger$ & $84.30 \pm 0.42$ & $84.69 \pm 0.39^\dagger$ & $\mathbf{85.67 \pm 0.47}$ & $85.22 \pm 0.13$ & $82.50 \pm 0.16^\dagger$ & $79.48 \pm 0.56^\dagger$ \\
LS-teacher students & $85.43 \pm 0.63$ & $84.88 \pm 0.11^\dagger$ & & $77.80 \pm 0.44^\dagger$ & & & \\
\bottomrule
\end{tabular}
\caption{A numeric counterpart to the original's Figure~5 for teacher $\alpha \in \{0, 0.1\}$: mean student top-1 (\%) by teacher and by the temperature $T$ applied to the teacher's softmax, $\beta{=}1$, mean $\pm$ sd over three seeds in every cell. $^\dagger$Extension E3, run under the same pipeline as the core cells. This is, to our knowledge, the first published numeric table for this configuration; both the original and the prior replication report it graphically only. Students of the smoothed teacher degrade monotonically as $T$ rises above 1 (item E's students below $T{=}1$ score lower, \S 4.3), consistent with the temperature qualification of \citet{chandrasegaran2022}; the contested cell is $T{=}1$, where the original reports harm and we find a tie.}
\label{tab:fig5}
\end{table}

\begin{figure}[t]
\centering
\includegraphics[width=0.85\textwidth]{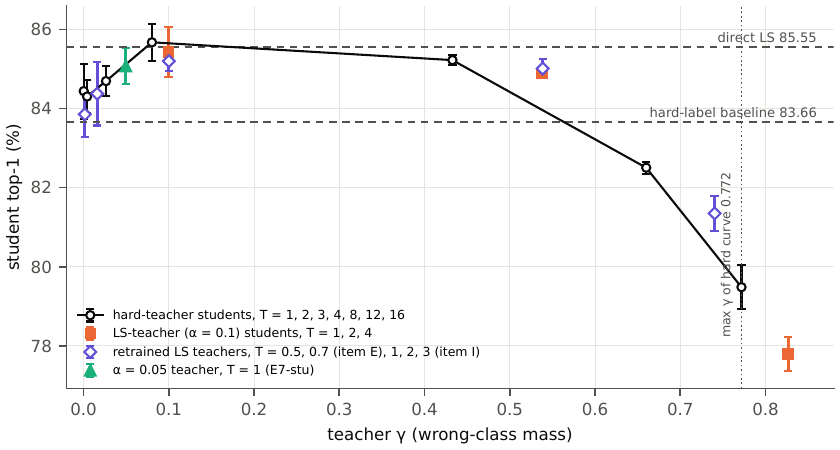}
\caption{Student accuracy against teacher $\gamma$, defined as $K/(K-1)$ times the teacher's mean total probability on the wrong classes, $1 - p_y$, on the training split (so $\gamma = \alpha$ for a label-smoothed target). Circles joined in $\gamma$ order: students of the hard teacher at $T = 1, 2, 3, 4, 8, 12, 16$. Squares: students of the label-smoothed teacher ($\alpha = 0.1$) at $T = 1, 2, 4$. Triangle: students of an $\alpha = 0.05$ teacher at $T = 1$ (extension E7-stu). Open diamonds: students of the retrained smoothed teachers at $T = 0.5$ and $0.7$ (item E) and $T = 1, 2, 3$ (item I). Dashed lines mark the direct label-smoothing students ($85.55$) and the hard-label baseline ($83.66$), both trained without a teacher. Points are three-seed means; error bars are seed standard deviations. The smoothed-teacher points at $\gamma \approx 0.54$ (extension E3 and item I) and item I's point at $\gamma \approx 0.74$ sit above the linearly interpolated hard-teacher curve; the point at $\gamma \approx 0.827$ lies beyond the hard curve's range (dotted vertical, maximum $\gamma = 0.772$) and is an extrapolation, untrusted as flagged in the text. Readings against the curve depend on its interpolation across the gaps $\gamma = 0.08$ to $0.43$ and $0.43$ to $0.66$ (\S 4.3).}
\label{fig:gamma}
\end{figure}

Comparing students at matched $\gamma$ makes the $T{=}1$ result clearer. Plotting student accuracy against teacher $\gamma$ rather than against $\alpha$ or $T$ separately (Figure~\ref{fig:gamma}), students of the smoothed teacher at $T{=}2$ ($\gamma \approx 0.538$) sit $+0.92$ points \emph{above} the linearly interpolated hard-teacher $\gamma$ curve (per seed $+0.79$ to $+1.01$; seed standard deviations $0.11$ for these students, and $0.13$ and $0.16$ at the neighbouring hard-teacher points, $T{=}8$ and $T{=}12$). The larger uncertainty is the interpolation: no hard-teacher point lies between $\gamma = 0.433$ and $0.660$, and local quadratics through the neighbouring triples give $+0.68$ and $+0.35$ for the mean (post hoc). Under either interpolation we see no smoothed-teacher penalty at matched $\gamma$ at this temperature. The $T{=}4$ smoothed-teacher points ($\gamma \approx 0.827$) lie beyond the hard curve's range (maximum $\gamma = 0.772$ at $T{=}16$) and are extrapolations; we flag them as untrusted and draw no conclusion from them. Students of an $\alpha{=}0.05$ teacher at $T{=}1$ (extension E7-stu, $\gamma \approx 0.0495$) score $85.07 \pm 0.45$, between the hard-teacher students at $T{=}1$ ($84.44$, $\gamma \approx 0.0002$) and the smoothed-teacher students at $T{=}1$ ($85.43$, student-weighted $\gamma \approx 0.0995$), which sits on the hard-teacher $\gamma$ curve (residual $-0.04$ at $\gamma \approx 0.0495$); at $T{=}1$, $\gamma \approx \alpha$, so these three arms cannot separate an ordering by $\gamma$ from one by $\alpha$; item E, where one $\alpha{=}0.1$ teacher at three temperatures gives three $\gamma$ values, does.

Two registered extensions (items E and H of the claim-strengthening package, \S 3.3) test the mechanism behind the $\gamma$ ordering. Item E retrained the smoothed teachers (ResNet-56/CIFAR-10, $\alpha{=}0.1$, seeds 0 and 1; top-1 $92.57$ and $92.81$, $\gamma(1) = 0.09990$ and $0.10033$) and distilled students at temperatures below 1, where sharpening the teacher reduces its $\gamma$ towards the hard teacher's range. At $T{=}0.5$ the students average $83.85$ at mean $\gamma = 0.00141$; the hard-teacher curve at that $\gamma$ gives $84.40$, a residual of $-0.54$, inside the $\pm 0.6$ margin: on-curve. At $T{=}0.7$ the students average $84.37$ at mean $\gamma = 0.01593$; the curve gives $84.51$, a residual of $-0.14$: on-curve. A pre-registered monotone condition on the same runs does not hold: student accuracy rises with temperature across the smoothed-teacher points ($83.85 < 84.37 < 85.43$, the last being the core $T{=}1$ students) instead of falling. That ordering is the one the hard-teacher curve itself predicts at the measured $\gamma$ values (curve values $84.40 < 84.51 < 85.65$ at $T = 0.5, 0.7, 1$), so the failed monotone condition and the on-curve results say the same thing: at a given $\gamma$, students of the smoothed teacher score about what students of the hard teacher score. This tension between the two deposited clauses was logged before the item E runs of record (deviation log, 2026-11-18 23:47), so the monotone failure was expected under the entropy account.

Read against the same curve, the earlier smoothed-teacher students (core runs at $T{=}1$; extensions E7-stu at $\alpha{=}0.05$ and E3 at $T{=}2$) are on-curve at $T{=}1$ (residual $-0.22$ at $\gamma \approx 0.0995$) and at $\alpha{=}0.05$, $T{=}1$ (residual $-0.04$ at $\gamma \approx 0.0495$), and above the curve at $T{=}2$ (residual $+0.92$, per-seed range $+0.79$ to $+1.01$, outside the $\pm 0.6$ margin). The $T{=}2$ students were distilled from the original teachers, whose checkpoints no longer exist, so that point cannot be rerun as it stands; item I, below, tests whether it recurs with retrained teachers.

Item H measures the erasure premise directly, as wrong-class ranking agreement between teachers. An exploratory analysis before item H was declared (deviation log, 2026-11-14) had already found the smoothed teachers' wrong-class distributions nearly uniform (normalised entropy $0.944$ and $0.941$, against $0.276$ and $0.280$ for the hard teachers); item H measures a different quantity, cross-teacher ranking agreement. Its hard teachers (seeds 0 and 1) score $93.14$ and $92.91$ (ECE-15 $0.0538$ and $0.0544$). The pairs come from four hard teachers (item H's seeds 0 and 1, item C's seeds 2 and 3) and four smoothed teachers (item E's seeds 0 and 1, item C's seeds 2 and 3), excluding same-seed pairs. Across those pairs, the mean Spearman correlation of the wrong-class distributions is $0.1550$ between a smoothed and a hard teacher (12 pairs), against $0.6174$ between two hard teachers (6 pairs, the null scale for seed variation alone). The gap, $0.4624$, is far above the pre-registered threshold of $0.10$, so erasure is present. The top-1 wrong-class agreement shows the same separation ($0.2624$ against $0.5039$). A descriptive cluster measure points the same way: on the training split, the within-class spread ratio of the smoothed teachers is $0.014$ to $0.016$, against $0.145$ to $0.161$ for the hard teachers.

We fixed the joint reading of items E and H before analysing either. At both temperatures item E tests, the students are on-curve while erasure is present, so the pre-committed reading applies at both; in the deposited words, ``erasure is real but does not cause the distillation penalty; the entropy account stands, and the original's explanation is corrected''. Because we detect no penalty in this configuration, we read it as follows: smoothing removes most of the teacher's wrong-class ranking structure (Spearman $0.155$ against $0.617$), yet at $T \leq 1$ students of the smoothed teacher come within the $\pm 0.6$ margin of what students of the hard teacher score at the same $\gamma$ (residuals $-0.54$, $-0.14$, $-0.22$ and $-0.45$). All four are negative (mean $-0.34$), so a cost of a few tenths of a point is not excluded; none reaches the margin under the deposited linear interpolation, although item I's $T{=}1$ point falls $0.57$ to $0.77$ below a local quadratic. The comparison at matched $\gamma$ is possible because the hard teacher's own temperature sweep spans the same range of $\gamma$ (about $0.0002$ to $0.77$).

Item I (Amendment 3) completes the temperature set from the same retrained teacher pair, distilling students at $T = 1, 2, 3$, three student seeds per temperature, student seed $s$ taught by teacher seed $s \bmod 2$. At $T{=}1$ the students average $85.20$ at student-weighted $\gamma = 0.10004$; the curve value is $85.65$ and the locked window $[85.05, 86.25]$: residual $-0.45$, on-curve. At $T{=}2$ the students average $85.01$ at $\gamma = 0.53857$; the curve value is $83.96$ and the window $[83.36, 84.56]$: residual $+1.05$, off-curve above. At $T{=}3$ the students average $81.35$ at $\gamma = 0.74028$; the curve value is $80.33$ and the window $[79.73, 80.93]$: residual $+1.01$, off-curve above, reported with the deposited caveat that the hard curve is steep at the $T{=}3$ $\gamma$, so the interpolated value is sensitive to the $\gamma$ measurement. These residuals use the deposited linear interpolation. The hard curve has two wide gaps: $\gamma = 0.080$ to $0.433$ ($T{=}4$ to $8$), which contains the $T{=}1$ smoothed-teacher points ($\gamma \approx 0.100$), and $0.433$ to $0.660$ ($T{=}8$ to $12$), which contains the $T{=}2$ points. A local quadratic through three neighbouring hard-curve points (a post-hoc check, logged after the fact) gives residuals of $+0.35$ to $+0.68$ (E3, $T{=}2$) and $+0.48$ to $+0.82$ (item I, $T{=}2$); $+0.90$ at $T{=}3$ from the only triple that brackets $\gamma = 0.740$; and $-0.34$ to $-0.53$ (core) and $-0.57$ to $-0.77$ (item I) at $T{=}1$. So both the above-curve readings at $T \geq 2$ and the on-curve reading of item I at $T{=}1$ depend on the curve's shape; the registered outcome words, computed by the deposited linear rule, stand. The above-curve $T{=}2$ point of extension E3 therefore recurs on the retrained teachers, and extends to $T{=}3$. Under the amendment's joint reading with item H, the $T{=}1$ outcome carries the reading already stated (erasure is real but does not cause the distillation penalty there, and the entropy account stands); at $T{=}2$ and $T{=}3$ the entropy account does not extend, since at matched $\gamma$ the smoothed teacher's students exceed the hard curve, so entropy alone does not explain what transfers at those temperatures, and both mechanisms may operate with no winner declared. Other work also limits the generality of the original's distillation claim: \citet{shen2021} find that label-smoothed teachers distil comparably or better in other settings, and \citet{yuan2020revisiting} revisit the relation between distillation and label smoothing as a form of regularisation.

\subsection{Extension: the unreported cell (Phase C) and the smoothing dose-response}
\begin{figure}[t]
\centering
\includegraphics[width=\textwidth]{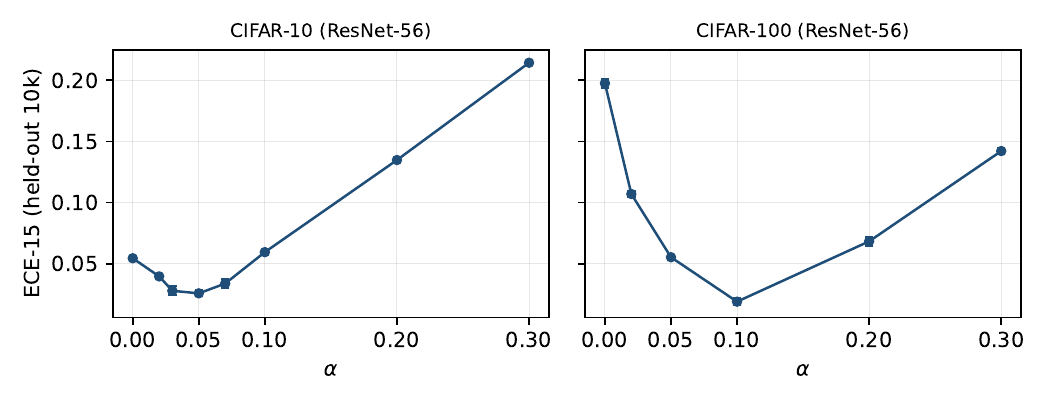}
\caption{Smoothing dose-response: ECE-15 against the smoothing level $\alpha$ for ResNet-56 on CIFAR-10 (left) and CIFAR-100 (right), three-seed means on the held-out 10k with seed standard deviations. Accuracy (not plotted) is flat in $\alpha$ on both datasets ($92.54$--$92.92$ on CIFAR-10, Table~\ref{tab:dose}; $67.94$--$68.61$ on CIFAR-100). The CIFAR-10 curve has a flat minimum over $\alpha = 0.03$--$0.05$ (values in Table~\ref{tab:dose}); the CIFAR-100 minimum sits at $\alpha = 0.1$. CIFAR-100 points at $\alpha \in \{0.02, 0.2, 0.3\}$ are extension E5; all other CIFAR-100 points are core arms.}
\label{fig:dose}
\end{figure}

On ResNet-56/CIFAR-10, a cell the original never reported, smoothing at $\alpha{=}0.1$ does not lower ECE: core arms give ECE-15 $0.0546 \pm 0.0018$ at $\alpha{=}0$ and $0.0596 \pm 0.0020$ at $\alpha{=}0.1$, with accuracy flat ($92.82 \pm 0.15$ vs $92.71 \pm 0.17$) while NLL improves ($0.464$ to $0.353$). Over five seeds (extension E4-C) the ECE increase persists ($\Delta = +0.0040 \pm 0.0030$, 95\% t-interval over five seeds $[+0.0003, +0.0077]$, up in 4 of 5 seeds). A dose-response sweep (extensions E7-C, E8-C, E9-C; three seeds per point) shows the shape (Figure~\ref{fig:dose}):

\begin{table}[h]
\centering
\small
\begin{tabular}{lcccccccc}
\toprule
$\alpha$ & 0 & 0.02 & 0.03 & 0.05 & 0.07 & 0.1 & 0.2 & 0.3 \\
\midrule
ECE-15 & 0.0546 & 0.0398 & 0.0280 & 0.0259 & 0.0340 & 0.0596 & 0.1348 & 0.2142 \\
Seed sd & 0.0018 & 0.0018 & 0.0036 & 0.0024 & 0.0036 & 0.0020 & 0.0016 & 0.0005 \\
Top-1 (\%) & 92.82 & 92.54 & 92.76 & 92.92 & 92.66 & 92.71 & 92.74 & 92.76 \\
\bottomrule
\end{tabular}
\caption{Dose-response on ResNet-56/CIFAR-10, three seeds per point throughout (core arms at $\alpha \in \{0, 0.1\}$; extension arms otherwise). ECE is U-shaped in $\alpha$ with a flat minimum over $\alpha = 0.03$--$0.05$; accuracy is flat everywhere. Metric-dependent minima (ECE-10 vs ECE-20 vs adaptive) are in Appendix~E; except under ECE-10 the $0.03$ vs $0.05$ differences are below seed standard deviation, so we report a flat minimum, not a point optimum.}
\label{tab:dose}
\end{table}

These results agree with prior work on this cell. \citet{wagner2025rescience} report accuracy from $93.33$ to $93.62$ on this cell for $\alpha$ from 0 to 0.3, flat in $\alpha$, with an ECE minimum at $\alpha{=}0.05$ ($0.028$; their Tables~2 and 3); \citet{kugathasan2023} report ECE $0.0292$ without smoothing and $0.0185$ at a validation-selected $\alpha$. Our $\alpha{=}0.1$ result does not contradict Wagner's minimum below $0.1$; our sweep puts the minimum at $\alpha = 0.05$ under ECE-15 ($0.0259 \pm 0.0024$), with $\alpha = 0.03$ within one seed sd ($0.0280 \pm 0.0036$), and shows ECE rising to $0.0596$ at $0.1$, $0.1348$ at $0.2$ and $0.2142$ at $0.3$, which a two-point design cannot show. Our absolute ECE at $\alpha{=}0$ ($0.053$--$0.056$) is close to Wagner's $0.049$ (trained on the full 50k training set, as their CIFAR-10 methods state, unlike its CIFAR-100 cell, which uses a 40k/10k file-order split, so its levels are not directly comparable with our 40k runs) and roughly double Kugathasan and Khan's $0.029$, whose split and selection protocol differ from both replications. The same U-shape appears on CIFAR-100 (extension E5): ECE $0.107$ at $\alpha{=}0.02$, $0.055$ at $0.05$, $0.019$ at $0.1$, then $0.068$ and $0.142$ at $0.2$ and $0.3$, with the signed confidence-minus-accuracy gap near zero at the ECE minimum ($+0.006$ at $\alpha{=}0.1$, $-0.072$ at $\alpha{=}0.2$; seed 0).

\subsection{Temperature scaling and the calibration floor}
The original reports temperature scaling \citep{guo2017calibration} and label smoothing reaching similar ECE endpoints. With cross-fitted scaling on the held-out set (the as-specified fit is invalid, \S 3.3), A1 at $\alpha{=}0$ fits $T \approx 2.29$--$2.36$ and reaches ECE $0.016$--$0.022$; at $\alpha{=}0.05$, $T \approx 1.07$ lowers ECE further, from $0.055$ with smoothing alone to $0.022$--$0.028$, about where temperature scaling the $\alpha{=}0$ model ends, so the two gains are not additive; at $\alpha{=}0.1$ the NLL-optimal temperature ($\approx 0.95$) \emph{raises} ECE, to $0.033$--$0.039$. On Phase~C, scaling takes $\alpha{=}0$ from $0.055$ to $0.005$--$0.007$ ($T \approx 2.74$--$2.92$) and $\alpha{=}0.1$ to $0.026$--$0.031$ ($T \approx 0.86$--$0.89$). At $\alpha{=}0.1$, adding an NLL-fitted temperature to the smoothed model is worse than temperature scaling alone on both cells: on A1, scaling alone reaches a mean ECE of $0.0186$, against $0.0358$ for $\alpha{=}0.1$ plus scaling (core seeds; values from the deviation log, as the core logits were not kept), and on item D's five seeds, whose logits are released, the same comparison gives $0.0165$ against $0.0347$ (post hoc; \S 5.2); on Phase~C, scaling alone ($0.005$--$0.007$) is below $\alpha{=}0.1$ plus scaling and below every smoothed arm in Table~\ref{tab:dose}. AlexNet at full schedule shows the same: scaling alone beats smoothing alone (Appendix~D). Regularised models are known to be harder to recalibrate post hoc \citep{wang2021}, and smoothing as entropy regularisation has earlier antecedents \citep{pereyra2017regularizing}. Training-time alternatives such as focal loss have also been compared with label smoothing, with and without post-hoc temperature scaling \citep{mukhoti2020calibrating}.

The floor can be computed (Appendix~B). For a perfectly calibrated model scored by 15-bin ECE, the plug-in estimator's expected value at $n = 10{,}000$ is $\approx 0.011$ under an accuracy-matched confidence distribution and $\approx 0.0073$ under the runs' own histograms (analytic de Moivre form and Monte Carlo agree to $\leq 0.0003$); at $n = 5{,}000$ the accuracy-matched floor is $\approx 0.016$. Subtracting the floor gives a like-for-like comparison: excess ECE (observed minus each arm's own floor) of $\alpha{=}0.1$ unscaled minus excess ECE of $\alpha{=}0$ with cross-fitted scaling is $+0.0003$ on the A1 core seeds (seed sd $0.0057$). On this cell the three core seeds show no detectable difference (95\% t-interval $\pm 0.014$, as wide as the ECE values compared), and item D's five seeds, whose logits are released, give $+0.0018$ ($[-0.0035, +0.0071]$; post hoc, \S 5.2); on the core seeds both stay above the $\approx 0.011$ floor (raw ECE $0.0192$ and $0.0186$). The decoupling of the two temperature criteria (Appendix~B) explains why the NLL-optimal temperature can raise ECE at $\alpha{=}0.1$: smoothing caps the training-optimal true-class probability at $1 - \alpha + \alpha/K$, so the full-distribution score gains by sharpening ($T < 1$) precisely where the top-label criterion is already calibrated.

\section{Discussion}
\subsection{The anchor gap}
Our ResNet-56/CIFAR-100 baseline misses the original's anchor: $68.09 \pm 0.34$ against $72.1 \pm 0.3$, a gap of about four points that survives the rerun-once rule of our execution guideline. We tested possible causes with fenced diagnostics. Gradient clipping is excluded (a clip-3.0 variant scored $67.62$, no better). TensorFlow-style weight-decay handling is excluded (DIAG-WD scored $65.93$, further below). A registered screen (item A of the claim-strengthening package, \S 3.3) then tested the three remaining single-factor candidates at $\alpha{=}0$, seed 0, under the A1 specification, against an advance bar of $70.1$: zero-padding (option-A) shortcuts in place of the projection shortcuts scored $68.37$; TensorFlow-style BatchNorm (momentum $0.01$, epsilon $10^{-3}$) scored $68.11$; TensorFlow-style initialisation (variance scaling) scored $67.31$. None reaches the bar, so the screen rules out a third set of causes alongside clipping and weight-decay handling, and no confirmation runs follow from it. Training-set size matters: training on the full 50k instead of the 40k split recovers about $+1.9$ points at $\alpha{=}0$ and $+2.3$ at $\alpha{=}0.05$ in our implementation across three seeds (test set: $67.98 \rightarrow 69.83$ and $68.16 \rightarrow 70.49$; Appendix~F). The original also trained on 40k images and reported on the other 10k, so training-set size cannot explain the gap between the two studies; it only shows what the smaller split costs. The prior replication reached $71.61$ on this cell, close to the original, so we compared our setup with its public code (exploratory items M and N, \S 3.3). Its reported number is the final epoch's, scored once, with no selection over epochs. Its recipe matches ours on the loss scale, gradient clipping, optimiser, weight decay, batch size, augmentation and schedule (within $0.3\%$ in steps). It differs in two settings: the normalisation constants, and a file-order split of the same sizes in place of our seeded permutation. Under our A1 specification at seed 0, the prior replication's normalisation scored $68.51$, its split $67.96$, both together $67.16$, and no clipping $68.01$. With the clip-3.0 and weight-decay diagnostics above and item A's three variants, that makes nine single-run changes with the network we implemented, none scoring above $68.51$. That points to the network: the one in the prior replication's code for this cell is not the CIFAR ResNet-56 of \citet{he2016deep} that we implemented.\footnote{Public repository of the prior replication, \url{https://github.com/sdwagner/re-labelsmoothing}, commit \texttt{b2956c2592fd\allowbreak 672490847eddb4\allowbreak d8b3b88428ffb6} (commit dated 2024-10-14, the repository's latest when we read it on 2026-12-01): \texttt{architectures/ResNet56.py}, with the stage strides at lines 123--125 (confirmed on 2026-12-02).} It is a pre-activation network whose three stages have widths $32$, $64$ and $128$ in place of $16$, $32$ and $64$, with a $7{\times}7$ stem, and it has $3.42$M parameters against $0.86$M in ours. The original's appendix cites the \texttt{tensor2tensor} ResNet code, with nine blocks per stage (so 56 layers) and gradient clipping at 1.0 added, and that code builds a network of the same kind: its CIFAR configuration is a pre-activation network with stage widths $32$, $64$ and $128$, a $7{\times}7$ stem at stride 1 followed by batch normalisation and ReLU, no max-pooling, and global mean pooling.\footnote{\url{https://github.com/tensorflow/tensor2tensor}, file \texttt{tensor2tensor/models/resnet.py}, hyperparameter sets \texttt{resnet\_cifar\_15} and \texttt{resnet\_cifar\_32} (filter sizes $16$, $32$, $64$ and $128$, the last three being the stage widths). We read the repository's latest version, last changed in 2023, after the original was published. Its CIFAR settings may have changed since 2019, so this describes the code the original cites, not necessarily the exact version it ran.} The prior replication therefore used the wider design, and the code the original cites builds it; whether the original's own runs used it cannot be checked (see the footnote). The network we implemented is the narrower one.

Trained under our A1 specification on our split, the prior replication's network (item N) scores $71.31 \pm 0.08$ over three seeds ($71.40$, $71.30$, $71.24$), closing $92\%$ of the gap to $71.61$; by the rule fixed before item N's runs, the architecture therefore accounts for the gap to the prior replication (an $\alpha{=}0$ mean of at least $70.1$). Its baseline ECE-15, $0.207$, is also close to the prior replication's $0.207$ (\S 4.1). Both comparisons cross splits and set one run of theirs against our three-seed mean; the $0.30$ points that remain are within our narrower baseline's seed spread (sd $0.34$) but about four times item N's own (sd $0.08$). At $\alpha{=}0.1$, under the same recipe and seeds, the network lowers ECE by $0.1655$ (95\% t-interval over seeds $[0.1581, 0.1729]$), against $0.1783$ for ours at seeds 0 to 2 (both from unrounded per-seed values). Its top-1 changes by $+0.83$ ($[-0.59, +2.25]$), positive at all three seeds, but three seeds cannot separate that from zero or from the original's $+0.6$. With the 50k diagnostic's $+0.68$, both of our higher-baseline settings show gains near the original's $+0.6$, but across our other seven CIFAR-100 configurations the gain does not rise with the baseline ($\rho = -0.50$; \S 4.2).

On a post-hoc reading, most of our gap to the original is consistent with network design rather than with our recipe. Item N's rule, fixed before its runs, set the gap to the original aside; we read the code the original cites only afterwards (Appendix~\ref{app:prov}). With the network we implemented, no recipe change we tried at the 40k split, including the prior replication's own settings, did better than $68.51$. With the wider design, which the prior replication used and the code the original cites builds, our implementation reaches $71.31$, inside the anchor band ($72 \pm 1.5$) that our baseline missed. Item N changes block type, stem and width together, so it does not isolate width. Item N is exploratory. It is our implementation of the prior replication's network, not a run of the original's code, and it leaves the registered anchor outcome as recorded; we did not test what remains between $71.31$ and the original's $72.1$. The C1 verdict does not hinge on the gap: our reduction ($0.142$) is $1.13\times$ the original's, and the verdict would stand for any reduction from $0.038$ to $0.378$, so a baseline effect would have to shrink our reduction below $0.038$ or raise it above $0.378$ to change it. The prior replication's own implementation lowers ECE at $\alpha{=}0.05$ by a similar amount ($0.154$ against our $0.142$).

Which conclusions depend on the gap? The verdicts score contrasts between arms trained identically within one implementation: the C1 change in ECE, the C2 accuracy deltas and the C3 ordering. These do not require our baseline to match the original's, but their size can depend on the baseline, and for calibration it does (\S 5.2). Absolute ECE levels and the level rows of Table~\ref{tab:threestudy} depend on the network and the baseline directly. The same caution applies when our accuracy gains are set against the original's: its $+0.6$ was measured from a baseline about four points above ours, probably on the wider design that its cited code builds (\S 5.1), on which our implementation gains $+0.83$ (item N).

\subsection{What generalises}
Three results may matter beyond this replication. First, on clean data, the calibration benefit of smoothing follows the baseline's overconfidence more than the architecture or the dataset: it is large where the unsmoothed ECE is $0.197$ (CIFAR-100), absent at $\alpha{=}0.1$ where it is $0.055$ (CIFAR-10), and it flips sign on AlexNet between the shortened and full schedules as the baseline's overfitting changes. Across the 14 clean configurations trained at $\alpha{=}0.1$ (seed means, phases that share a specification pooled; distillation students excluded; one is the test-set DIAG-50K diagnostic), ECE-15 lies between $0.014$ and $0.074$, while the 24 configurations trained at $\alpha{=}0$ range from $0.026$ to $0.262$ (Appendix~\ref{app:evidence}). On the locked line (below), each $0.01$ of unsmoothed ECE adds about $0.013$ to the reduction at $\alpha{=}0.1$, so the smoothed ECE it predicts falls by about $0.003$ per $0.01$ of baseline, where the constant rival (below) predicts no change; in the cells we ran, below about $0.06$ smoothing raised ECE, overshooting past the dose-response minimum (Table~\ref{tab:dose}) once the baseline was already close to calibrated. Counted over the 14 clean configurations trained at both levels, smoothing raised ECE in all four whose unsmoothed ECE was below $0.06$ (two of item B's cells, A2r and Phase~C) and lowered it in all ten above, to between $0.014$ and $0.060$ (post hoc and descriptive; deviation log, 2026-12-16 23:49, 2026-12-17 00:06 and 01:12). The split at $0.06$ is the locked line's registered zero crossing ($0.0595$), rounded, so it is not independent of the data: the line was fitted to four of the 14 (A1, A2r, E10-AL and Phase~C). Among the other ten (the nine prospective cells of items B, J, L and N, and the test-set DIAG-50K diagnostic, whose first runs predate the line), smoothing raised ECE in both below $0.06$ and lowered it in all eight above. The line, deposited before the runs we report for the nine prospective cells, predicts the sign of $\Delta$ECE correctly in all nine (below); far above the zero crossing the sign is nearly certain, so the informative cells are the three near it (two of item B's cells and item L's CIFAR-10 cell). Where smoothing leaves ECE is not fixed across architectures: from a similar baseline, the prior replication's wider network ends at a smoothed ECE of $0.042$, against $0.019$ for ours (item N, below). Architecture is known to be a major determinant of calibration \citep{minderer2021revisiting}; item N suggests that it also affects where smoothing leaves ECE.

Second, on A1, smoothing alone at $\alpha{=}0.1$ and temperature scaling alone showed no detectable difference. On item D's five seeds, whose logits are released, the excess-ECE difference is $+0.0018$ (seed sd $0.0043$, 95\% t-interval $[-0.0035, +0.0071]$; a post-hoc recomputation, logged before it was run), and the smoothed model's unscaled ECE-15 is $0.0186$ against $0.0165$ for temperature scaling alone; on the core seeds the excess-ECE difference was $+0.0003$ (seed sd $0.0057$, 95\% t-interval $\pm 0.014$; logged only, as the core logits were not kept). Adding an NLL-fitted temperature to the smoothed model is worse than temperature scaling alone ($0.0347$ against $0.0165$ on item D; $0.0358$ against $0.0186$ on the core seeds), because that temperature sharpens the smoothed model and raises its ECE (\S 4.5). Third, ECE near the estimator floor cannot be read at face value: the plug-in bias at $n = 10$k is $\approx 0.011$ at A1's accuracy (the analytic floor of Appendix~B; lower at CIFAR-10 accuracies), the NLL-optimal and ECE-optimal temperatures decouple under smoothing, and the wrong-class structure is already nearly uniform at the smallest smoothing level tested (on ResNet-56/CIFAR-10, normalised non-top-class entropy rises from $0.29$ at $\alpha{=}0$ to $0.95$ at $\alpha{=}0.02$, Appendix~E), none of which a single ECE number shows. For distillation, at temperatures up to 1 our data order students by the teacher's $\gamma$ rather than its $\alpha$; at $T{=}2$ and $3$ the smoothed teacher's students sit above the linearly interpolated hard-teacher curve, a reading that depends on how the curve is interpolated between $\gamma = 0.43$ and $0.66$. Within the range the hard curve covers, no smoothed-teacher penalty at matched $\gamma$ reaches the $\pm 0.6$ margin under the deposited linear interpolation, but all residuals at $T \leq 1$ are negative ($-0.04$ to $-0.54$).

\begin{figure}[t]
\centering
\includegraphics[width=\textwidth]{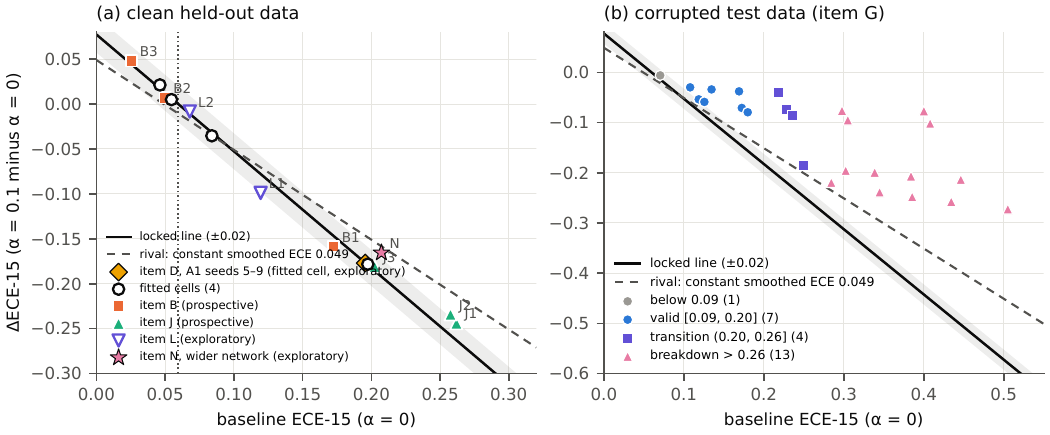}
\caption{The locked calibration relation and its limits. Panel (a), clean held-out data: observed $\Delta$ECE against baseline ECE-15. The solid line is the locked relation $\Delta\mathrm{ECE} = +0.0774 - 1.2996 \times \mathrm{ECE}_{\mathrm{baseline}}$, fitted to the four open circles; the dashed line is the rival constant smoothed-model ECE of $0.049$; the shaded band, drawn in both panels, is the $\pm 0.02$ tolerance. Filled squares are item B's three prospective cells; the filled diamond is the item D A1 seeds 5--9 mean, a fitted cell shown as an exploratory check; filled upward triangles are item J's three discriminating cells, prospective under Amendment 3; open downward triangles are item L's two exploratory mid-range cells, and the star is item N's wider network (exploratory), where the line misses by $0.0065$. The fitted markers are drawn above the diamond. The vertical line marks the zero crossing at baseline ECE $0.0595$. Panel (b), corrupted test data: item G's 25 configuration-by-severity means on CIFAR-10-C and CIFAR-100-C (test set), coloured by baseline zone (grey: below the registered zones, under $0.09$; blue: valid zone $[0.09, 0.20]$; violet: transition $(0.20, 0.26]$; magenta: breakdown above $0.26$); the locked line and the rival are overlaid with no refit. Item G points are a secondary test-set extension.}
\label{fig:law}
\end{figure}

The first result can be written as a quantitative relation (Figure~\ref{fig:law}). Four cells of this study (A1, A2r, the full-schedule AlexNet arm E10-AL, and Phase~C) span baseline ECE-15 from $0.046$ to $0.197$; a line fitted to those four cells and locked in the registered amendment, deposited before the runs we report for the cells it was tested on, is
\[
\Delta\mathrm{ECE} \;=\; +0.0774 \;-\; 1.2996 \times \mathrm{ECE}_{\text{baseline}},
\]
with residual standard deviation $0.004$ and a zero crossing at baseline ECE $0.0595$ (from the unrounded coefficients): smoothing is predicted to lower ECE above that baseline and to raise it below. A registered prospective test (item B) ran three new cells and compared each against the locked line at its measured baseline, tolerance $\pm 0.02$, with no refitting.\footnote{Predictions use the unrounded measured baselines, so they can differ in the fourth decimal from values recomputed from the rounded baselines shown.} B2 and B3 landed outside the zone the amendment targeted ($[0.09, 0.18]$; baselines $0.0500$ and $0.0255$) and were scored at their measured baselines, as the rule provides; B3 lies below the fitted range ($0.046$--$0.197$), so it tests the line by extrapolation, and the line predicted the ECE increase there to within $0.0041$. All three cells agree with the line: B1 (ResNet-56/CIFAR-100, half schedule; baseline $0.1725$) observed $\Delta\mathrm{ECE} = -0.1587$ against a prediction of $-0.1467$; B2 (ResNet-110/CIFAR-10; baseline $0.0500$) observed $+0.0068$ against $+0.0125$; B3 (ResNet-56/CIFAR-100, weight decay $10^{-3}$; baseline $0.0255$) observed $+0.0483$ against $+0.0443$. The sign matches the prediction in all three cells, including the two cells below the zero crossing, where smoothing raises ECE. We state the line for smoothing at $\alpha{=}0.1$ on clean held-out data, the setting of the four cells it was fitted on; we added the restriction to clean data after the corruption test below failed. A named rival, a constant smoothed-model ECE of $0.049$ (the mean $\alpha{=}0.1$ ECE-15 of the four fitted cells, $0.0487$), predicts nearly the same $\Delta$ECE across item B's baseline range (the two predictions differ by at most $0.023$ there), so item B was not designed to separate the two. It confirms the line; scored cell by cell at the same $\pm 0.02$ tolerance (a post-hoc comparison; item B's rule scores only the line), the rival misses B1 (error $0.0352$) and B3 (error $0.0248$) and passes B2 (error $0.0078$), so the separation across this range is small. The discriminating cells sit at baselines of $0.20$ to $0.29$, where the predictions separate by $0.032$ to $0.059$. The prior replication's CIFAR-10 $\alpha{=}0$ ECE of $0.049$ (\S 4.4) is a different quantity from this rival constant; the equal digits are a coincidence.

Calibration is known to degrade under dataset shift \citep{ovadia2019can}. Under corruption the line no longer holds, and it fails in a specific way (item G, a secondary test-set extension on CIFAR-10-C and CIFAR-100-C \citep{hendrycks2019}; item B's outcome stands on its own cells). Within a configuration, raising the corruption severity from 1 to 5 raises the baseline ECE by $0.15$ to $0.28$ while $\Delta$ECE changes by only $0.023$ to $0.053$, where the line would predict changes of $0.19$ to $0.37$, so the observed points move away from the line as severity grows. In the pre-registered valid zone (baseline ECE in $[0.09, 0.20]$, seven points), no point falls within $\pm 0.02$ of the line (deviations $+0.0230$ to $+0.1044$): the valid zone is not confirmed. Over the twelve points with baseline at most $0.26$, the rival constant fits better than the line (mean absolute error $0.0555$ against $0.0773$): the line is not favoured under corruption. Above a baseline of $0.26$ the breakdown is confirmed (thirteen points, mean signed deviation $+0.2216$), although above about $0.29$ the deviation is largely forced by the estimator floor and carries little information; the rank relation between baseline and smoothed ECE is intermediate (Spearman $\rho = 0.582$). The line therefore does not describe what happens inside one configuration as its inputs are corrupted.

An exploratory check on one of the fitted cells points the same way; we report it as a consistency check only. The A1 configuration is one of the four cells the line was fitted on (baseline ECE $0.1974$). Item D (\S 4.2) added five new seeds of that configuration (seeds 5 to 9); their mean ECE-15 is $0.1955$ at $\alpha{=}0$ and $0.0186$ at $\alpha{=}0.1$, a mean $\Delta\mathrm{ECE}$ of $-0.1770$, against $-0.1767$ from the locked line at that baseline and $-0.1465$ from the rival (per-seed values in \texttt{manifest.csv}). Because the cell is a fitted cell, and because item D was registered for its accuracy equivalence test rather than for this comparison, the agreement shows that the fitted point was not a lucky draw of its original three seeds; it is not evidence that the line generalises, and the generalisation question rests on items B, G and J.

Item J (Amendment 3) runs the discriminating cells: three new CIFAR-100 configurations at $\alpha \in \{0, 0.1\}$ over three seeds, chosen so their baselines land where the two predictions separate, with the headline rule fixed in the amendment before any run. J1 (ResNet-56, A1 specification with weight decay $0$) measures baseline $0.2619$ and $\Delta\mathrm{ECE} = -0.2439$: the line predicts $-0.2629$ (error $0.0190$, inside $\pm 0.02$) and the rival predicts $-0.2129$ (error $0.0310$, outside). J2 (ResNet-110, weight decay $0$) measures baseline $0.2576$ and $\Delta\mathrm{ECE} = -0.2340$: the line predicts $-0.2574$ (error $0.0234$) and the rival $-0.2086$ (error $0.0254$), so neither passes and the cell is not decisive. J3 (ResNet-56, schedule extended to $96{,}000$ steps) measures baseline $0.2024$ and $\Delta\mathrm{ECE} = -0.1807$: the line predicts $-0.1856$ (error $0.0049$, inside) and the rival $-0.1534$ (error $0.0273$, outside). Over the three cells the line's mean absolute error is $0.0158$ against the rival's $0.0279$, and the line passes on two of three cells against the rival's none, so under the amendment's rule the headline outcome is that the line is favoured over the rival on clean data, in the range where the two separate. In these three cells the smoothed ECE stays near $0.02$ ($0.0180$, $0.0236$ and $0.0217$ for J1, J2 and J3). Two qualifications belong with this outcome. Our own 2026-11-18 deposit expected the linear form to fail in this range: the line reaches the estimator floor at a baseline of about $0.22$ and predicts a smoothed ECE of zero at $0.258$, and two of the three item J cells (J1 at $0.262$, J2 at $0.258$) lie there. J1 also passes only by its tolerance: at J1's baseline the line predicts a smoothed ECE of $-0.001$, which is impossible, against an observed $0.018$, and the error of $0.0190$ falls just inside $\pm 0.02$. The registered comparison is the line against the rival on mean absolute error, and that outcome stands, but we do not read it as evidence that the relation stays linear above a baseline of about $0.22$. The item I--J addenda report in the supplement (ADDENDA\_v009) lists eight departures from the deposited amendment; four concern item J alone and two concern items I and J together (Appendix~\ref{app:prov}), and none changes a cell, window or decision rule.

Two exploratory clean cells test the middle of the range, between item B's cells at baselines $0.050$ and $0.1725$, where no prospective cell had landed (item L, \S 3.3). The rule was fixed before the runs: a cell counts if its baseline lies in $[0.06, 0.17]$, and it is scored as in item J. L1 (ResNet-56/CIFAR-100, A1 specification at $16{,}000$ steps) measures baseline $0.1195$ and $\Delta\mathrm{ECE} = -0.0989$. The line predicts $-0.0779$ (error $0.0210$, just outside $\pm 0.02$) and the rival $-0.0705$ (error $0.0284$). L2 (ResNet-56/CIFAR-10, weight decay $0$) measures baseline $0.0679$ and $\Delta\mathrm{ECE} = -0.0083$. The line predicts $-0.0109$ (error $0.0026$) and the rival $-0.0189$ (error $0.0106$), so both pass. Under the rule the line is partially confirmed in the middle range, on one of two cells, with mean absolute error $0.0118$ against the rival's $0.0195$. L1 misses by $0.001$, in the direction of more benefit than the line predicts.

Item N's network (\S 5.1) gives one more exploratory clean cell, on an architecture none of the fitted or tested cells used, scored as in item J by a rule fixed before its runs. Its baseline, $0.2073$, lies in item J's discriminating range and below the point, about $0.22$, where the line reaches the estimator floor, so the line is tested there without that complication. The cell measures $\Delta\mathrm{ECE} = -0.1655$. The line predicts $-0.1920$ (error $0.0265$, outside $\pm 0.02$) and the rival $-0.1583$ (error $0.0072$, inside), so the line fails and the rival passes. Smoothing takes this network to an ECE of $0.042$, near the rival's constant $0.049$ and far from the line's $0.015$. Our own network under the same recipe, the fitted A1 cell, starts from a similar baseline ($0.197$) and ends at $0.019$. In this one comparison, then, baseline ECE alone does not fix the smoothed ECE once the architecture changes. The cell is exploratory and leaves item J's registered outcome as it stands, but it limits what the line can claim: on the one new architecture we tried, it misses.

Taken together, on clean data the line passed five of the six registered prospective cells (B1--B3, J1 and J3; J2 missed by $0.0034$, and J1 passed by $0.0010$ with an impossible predicted smoothed ECE of $-0.001$), one of the two exploratory mid-range cells (L2; L1 missed by $0.0010$), and missed item N's wider network by $0.0065$. Across these nine clean cells not used in the fit (a post-hoc pooling of registered and exploratory cells) it passes six against the rival's three (mean absolute error $0.0132$ against $0.0220$) and predicts the sign of $\Delta$ECE in all nine. Read as smoothed ECE (post hoc), the nine cells form two groups: $0.057$ to $0.074$ in the three with baselines below $0.07$, and $0.014$ to $0.024$ in the five high-baseline cells on our narrower ResNets (baselines $0.12$ to $0.26$), across which the line's prediction falls from about $0.042$ to $-0.001$; item N's wider network sits apart at $0.042$. Within the high-baseline group the smoothed ECE is flat rather than falling as the line predicts, so the line's advantage over the constant rival ($0.049$) comes from spanning the two groups, not from following a trend within either. Under corruption it does not hold (item G).

A floored variant of the line, scored after item J's results were known, is described in Appendix~\ref{app:explor}; it describes those cells and is not a test.

\subsection*{Limitations}
We tested only the original's CIFAR cells: its Tables~2 and~3 also report Inception-v4 on ImageNet, and it studies machine translation as well; we ran neither, so our verdicts say nothing about them. For distillation, our teachers use $\alpha$ of at most $0.1$, below the first non-zero level of the original's teacher grid, and the premise of C3, a more accurate smoothed teacher, was absent at the registered $\alpha{=}0.1$; our C3 verdict says nothing about larger teacher $\alpha$. Core arms use three seeds, as registered; extensions and registered items take the Phase~C headline cell and A2r to five seeds (E4-C, E4-A2) and A1 to ten (item D). One implementation throughout: framework-port effects are part of what a replication measures, but a third implementation would sharpen the arbitration. The network we implemented for ResNet-56 differs from the design in the code the original cites (pre-activation blocks, twice the stage widths, a $7{\times}7$ stem; $3.42$M parameters in the prior replication's version against our $0.86$M), which the prior replication also used (\S 5.1). The registered verdicts rest on the narrower network; the wider design was run only in exploratory item N, at three seeds and at $\alpha \in \{0, 0.1\}$. The calibration line was checked on one architecture outside the configurations it was fitted and tested on, and it missed there (item N, exploratory, \S 5.2). Phase~B's core design uses two teacher seeds per arm; items C and K bring the paired design to twelve teacher seeds per arm (seeds 0--11), and items E and H retrain teachers at seeds 0 and 1. Two analyses the protocol added were carried out only in part or not at all. The cross-backend agreement check was not run. Reliability diagrams exist for the 30 conditions of the registered packages (Appendix~H), but not for the core phases, whose held-out logits were not kept; the core report generated while those logits existed and the core study's own addenda snapshots (v001 to v007, the last dated 2026-11-14; a separate series from the packages' ADDENDA\_v007 to v009 in the supplement) do not survive, so their logit-level values (core bootstrap intervals, temperature-scaling tables, classwise, entropy and Brier-decomposition measures) can be checked only where the deposited decision log or the deviation log records them. Some are recorded in neither: the Phase~C temperature-scaling temperatures and its $\alpha{=}0.1$ + TS range, the CIFAR-10 Brier reliability minimum and the absolute AlexNet resolution values, the entropy and classwise measures, and the core runs' histogram-matched floor. Appendix~\ref{app:evidence} lists them as ``no surviving record'', and they cannot be checked at all. For the comparison of smoothing with temperature scaling, item D's released logits give a recomputation that can be checked (\S 5.2). Students of high-temperature teachers are evaluated at $T{=}1$ as specified, which inflates their ECE by construction; so we do not interpret those ECE values. The CIFAR-10 dose-response arms (E7-C to E9-C) and the full-schedule arm (E10-AL) are post-hoc extensions and the CIFAR-100 dose points (E5) are extensions logged before the first run; all are labelled as such wherever they appear, and no verdict rests on them.

\section{Reproducibility Statement}
The supplement released with this submission contains the full run manifest (284 rows: the 130 core rows, the 83 rows of the registered packages and the 71 rows of the exploratory runs, including voided and superseded runs with their recorded statuses), per-run training curves, all analysis and training code, including the scripts behind the manuscript's figures and descriptive summaries, the deviation log, and anonymised copies of the three deposited versions of the protocol (v1 to v3). The protocol's self-recorded lock date is 2026-11-05, before the first run; it was first deposited with a public timestamp on 2026-11-14, after the core analyses (\S 3.1). The deposit identifiers are withheld for review and will be given in the final version. For the core runs, per-item logits were not kept after the analyses, although the protocol said they would be, so the core tables are reproducible by retraining with the released code and manifest rather than by re-scoring saved outputs; the manifest's aggregate metrics are the values reported here. For the registered packages (items A to J, \S 3.3), held-out logits and model checkpoints were retained for every run and are released in the per-item packages; all 83 package runs were re-scored independently from those logits, with top-1 agreeing exactly, ECE-15 agreeing to within $5 \times 10^{-7}$ for items A to H and recomputing exactly for items I and J. The exploratory runs' logits are released in their packages, so they can be re-scored the same way. Model checkpoints are released for all 154 package runs, so each model can also be re-evaluated without retraining. Appendix~\ref{app:evidence} maps each headline claim to the record that holds it and says how to check it. Beyond verification, the study adds the full-schedule AlexNet arm, the eight-point dose-response, and the two floor analyses, so the artifact supports re-execution of both the replication and its extensions.

\bibliographystyle{plainnat}
\bibliography{references}

\clearpage
\appendix
\section{Per-seed values, Phase A1}
Core seeds 0--2. ECE-15 at $\alpha{=}0$: $0.1937 / 0.1980 / 0.2006$; at $\alpha{=}0.05$: $0.0552 / 0.0566 / 0.0545$; at $\alpha{=}0.1$: mean $0.0192$. Top-1 at $\alpha{=}0$ (kept reruns): $68.24 / 68.33 / 67.70$; at $\alpha{=}0.1$: $67.72 / 68.70 / 68.61$. Extension E1 seeds 3--4 at $\alpha{=}0$: $68.16 / 68.17$. Per-seed values for all 284 runs are in the supplement manifest.

\section{The ECE floor and the temperature decoupling (D1/D2)}
D1 (assumptions and derivation in the supplement code, \texttt{analysis\_d1d2.py}): for a perfectly calibrated model, $\mathbb{E}[\mathrm{ECE}\text{-}15] = \frac{1}{n}\sum_b \mathbb{E}|S_b - n_b \bar{c}_b|$ with $S_b$ binomial (de Moivre closed form) or Poisson-binomial (Monte Carlo); the two agree to $\leq 0.0003$ in every cell.

The closed form itself was validated under a registered check (item F) against Monte Carlo on a 96-cell grid: two confidence-distribution constructions (a rescaled held-out confidence pool, and a moment-matched beta distribution), accuracies $0.7$ to $0.95$, sample sizes $1{,}000$ to $50{,}000$, and $10$, $15$ and $20$ bins. A1's accuracy, $0.681$, lies just below this range, so the floor quoted for it is a short extrapolation of the checked formula. All 96 cells agree within $0.001$, the largest difference being $0.00017$, so the floor values quoted in this appendix rest on a checked formula rather than on the simulation alone. Equal-mass bins and the debiased estimator reduce this bias \citep{roelofs2022}. Floors: accuracy-matched $\approx 0.011$ at $n{=}10$k and $\approx 0.016$ at $n{=}5$k; histogram-matched $\approx 0.0073$ at $n{=}10$k. The observed $\alpha{=}0$ ECE ($0.19$--$0.20$) is roughly $18\times$ its floor; $\alpha{=}0.1$ unscaled ($0.017$--$0.023$) sits just above the floor's 95\% band. D2: under smoothing the training-optimal true-class probability is capped at $p_y^* = 1 - \alpha + \alpha/K$; the NLL stationarity condition weighs the full distribution while top-label ECE weighs only the maximum, so their optimal temperatures decouple as $\alpha$ grows. Observed cross-fitted temperatures: $\alpha{=}0$: $T_{\mathrm{NLL}}$ $2.29$--$2.36$ vs $T_{\mathrm{ECE}}$ $2.30$--$2.42$; $\alpha{=}0.05$: $1.06$--$1.09$ vs $1.10$--$1.15$; $\alpha{=}0.1$: $0.94$--$0.96$ vs $0.99$--$1.04$, with $T_{\mathrm{NLL}}$ raising ECE on 6 of 6 seed-halves. Between $35\%$ and $44\%$ of correct held-out predictions exceed the cap at $\alpha > 0$: the cap is a training optimum, not a held-out bound.

\section{Brier decomposition}
CIFAR-100 (A1): reliability falls from $0.0811$ at $\alpha{=}0$ to $0.0317$ at $\alpha{=}0.1$ (logged means); over five seeds (core plus E1), the Brier score is minimised at $\alpha{=}0.1$ ($0.4425$); resolution rises slightly, $+0.0124$ with 95\% CI $[+0.0085, +0.0178]$, about a fifth of the Brier gain, with reliability carrying the rest. CIFAR-10 (Phase~C): reliability is minimised at $\alpha{=}0.07$ ($0.00752$) and Brier at $\alpha{=}0.05$ ($0.1198$). AlexNet: A2r $\alpha{=}0$: Brier $0.2360$, reliability $0.00942$, resolution $0.67105$; A2r $\alpha{=}0.1$: $0.2126$, $0.01028$, $0.69675$; E10-AL $\alpha{=}0$: $0.2395$, $0.01749$, $0.67478$; E10-AL $\alpha{=}0.1$: $0.2103$, $0.00866$, $0.69702$.

\section{Training fit, AlexNet arms}
Final-epoch running train accuracy, train-minus-held-out gap, and loss minus the $\times 3$-scaled smoothing entropy floor, mean $\pm$ sd over three seeds. A2r $\alpha{=}0$: $91.23 \pm 1.06\%$, $+7.57 \pm 0.55$, $0.7685 \pm 0.0857$. A2r $\alpha{=}0.1$: $93.81 \pm 0.45\%$, $+8.26 \pm 0.42$, $0.5511 \pm 0.0237$. E10-AL $\alpha{=}0$: $96.03 \pm 0.63\%$, $+11.66 \pm 0.32$, $0.3473 \pm 0.0512$. E10-AL $\alpha{=}0.1$: $97.49 \pm 0.27\%$, $+11.77 \pm 0.23$, $0.2779 \pm 0.0167$. Cross-fitted temperature scaling on E10-AL: $\alpha{=}0$ fits $T \approx 1.9$--$2.1$ and reaches ECE $0.0079 \pm 0.0012$; $\alpha{=}0.1$ fits $T \approx 0.81$ and reaches $0.0252 \pm 0.0011$; the contrast $(\alpha{=}0 + \mathrm{TS}) - (\alpha{=}0.1 \text{ unscaled})$ is $-0.0408 \pm 0.0014$.

\section{Binning sensitivity and related measurements}
Headline contrasts are stable across ECE-10, ECE-15, ECE-20, and adaptive ECE; C1's delta is $\approx -0.142$ under every binning, and the A1 contrast $\alpha{=}0.1$ minus ($\alpha{=}0$ + cross-fitted TS) is $+0.0006$ in raw ECE-15 ($+0.0003$ in the excess-ECE form of \S 4.5, which subtracts each arm's own floor). On the Phase~C dose-response, ECE-15, ECE-10, NLL, and Brier put the minimum at $\alpha{=}0.05$ while ECE-20 and adaptive ECE put it at $0.03$; the differences are below seed standard deviation except under ECE-10, hence the flat-minimum report in Table~\ref{tab:dose}. Classwise ECE is U-shaped with the top-label curve on both datasets (minima at $\alpha = 0.03$--$0.05$ on CIFAR-10, $0.05$--$0.1$ on CIFAR-100). On ResNet-56/CIFAR-10, normalised non-top-class entropy of the predictive distribution jumps from $0.29$ at $\alpha{=}0$ to $0.95$ at $\alpha{=}0.02$ and stays in $0.96$--$0.99$ thereafter, so on that dataset the wrong-class structure is nearly uniform from the smallest smoothing level tested, even where top-label calibration is still improving. On CIFAR-100 the rise is gradual, from $0.19$ at $\alpha{=}0$ to $0.92$ at the largest level tested.

\section{Diagnostics and the penultimate projection}
DIAG-50K (fenced diagnostic; models trained on the full 50k, evaluated on the official test set): $\alpha{=}0$ top-1 $69.94 / 69.95 / 69.61$ (mean $69.83$); $\alpha{=}0.05$: $70.50 / 70.61 / 70.36$ (mean $70.49$); $\alpha{=}0.1$: $70.50 / 70.88 / 70.15$ (mean $70.51$; seeds 1 and 2 exploratory, run after the registered packages), ECE-15 $0.0221 / 0.0152 / 0.0211$. Gradient-clip diagnostic (ResNet-56/CIFAR-100, $\alpha{=}0$, clip 3.0): $67.62$. DIAG-WD (TensorFlow-style weight decay in the loss): top-1 $65.93$, ECE-15 $0.2356$, NLL $2.378$. Penultimate-layer projection (A1, within-class spread over mean centroid distance): $\alpha{=}0$: train $0.228 \pm 0.010$, validation $0.432 \pm 0.008$; $\alpha{=}0.1$: train $0.165 \pm 0.009$, validation $0.440 \pm 0.027$. Training-set tightening is consistent across all three seeds; there is no consistent validation effect.

\section{Provenance of each run family}
\label{app:prov}
\paragraph{Deposits.} The deposited protocol text carries its dated decision log; its entries up to 2026-11-09 state that no run existed when they were made. The v2 deposit states that items B, C, D, E, G and H had not been analysed when it was made (at 19:54 PST on 2026-11-18, by the deposit record), and fixes their interpretation readings; items A and F were run and analysed earlier that day under texts fixed before their runs, so the deposit does not predate their analyses. The deposit text also records that item F's analysis used item D's five $\alpha{=}0$ runs (seeds 5--9) of the first execution and that some item E student results had been recorded, both before it was made. The deposit records, whose identifiers are withheld for review, are the authority on the deposit timestamps; the deviation log records the v3 deposit and is consistent with the dates of v1 and v2.

\paragraph{Executions of the A--H package.} The package was executed three times. Hardware losses ended the first execution (2026-11-18) and the second (2026-11-19) partway through; item A's runs of record come from the second execution and those of items B to H from the third. Outcomes from the earlier executions were known before the runs of record and were used only as discrepancy checks, against thresholds fixed before the second execution produced any result (for example, a per-run top-1 difference above 1.0 point). Three runs crossed the per-run threshold (item A's TensorFlow-style initialisation, $-1.38$ points against the first execution, and two of item E's $T{=}0.5$ students, $+1.08$ and $-1.27$ points against the second). No decision or outcome word changed: no item A variant reached the advance bar of $70.1$ in either execution, and item E's students were on-curve in both.

\paragraph{The C3 verdict history.} The working verdict in the deposited decision log (2026-11-11) and our first verdict of record (2026-11-12) read ``not replicated as stated''. Their stated grounds were that the three arms are tied within seed noise and that the smoothed teacher is not the more accurate one. The registered rule allows seed-noise ties and does not test the premise; applied as written, it returns ``replicated''. We replaced it with the rule's outcome by a decision made on 2026-11-30, after the core results and the registered C3 extensions (items C, E, H and I) were known; the decision was entered in the deviation log on 2026-12-15, fifteen days after it was made, and a later entry (2026-12-16 15:06) corrects that entry's description of the earlier grounds. The template report and the deviation-log copies inside the per-item packages predate the change and still carry the earlier wording.

\paragraph{Departures affecting item J.} ADDENDA\_v009 lists eight departures from the deposited amendment; four concern item J alone, and two concern items I and J together (the environment of record is logged in the addenda report rather than in each item's findings, and some analysis branches never ran on real data). (i) A discrepancy check taken from a superseded draft stopped the queue and killed one J2 $\alpha{=}0$ run 7 s after it started; it was rerun from scratch with the same seed, although the deposit's failed-run rule names only host loss, crash and NaN loss. (ii) While diagnosing that stop, we displayed the end-of-run lines (top-1 and ECE-15) of J1's three $\alpha{=}0.1$ runs before all 18 item J runs had finished, which the deposited rule does not allow, and the saved $\alpha{=}0.1$ logits were later opened for shape and finiteness checks only. (iii) The run IDs use the prefix P1J1\_ rather than P1J1-. (iv) A one-run launcher outside the two named code changes started two J3 runs alongside the queue, so four J3 runs shared the GPU for part of their time. No $\Delta$ECE or comparison was computed from the early $\alpha{=}0.1$ lines before the single analysis; the item J analysis code was written afterwards, from the deposited text, which fixes the cells, the tolerance and the decision rule. All eight are stated in full in ADDENDA\_v009.

\paragraph{Exploratory items M and N.} Item M was revised once, after its first run had started: two planned runs were cancelled before they began, and three were added. The prior replication's public code showed that the two cancelled changes, an unscaled loss and no weight decay on BatchNorm and bias parameters, would test settings that code shares with ours, so they could not explain the difference between the two studies. We cancelled them and tested instead the two settings where the codes differ. Item N was added after item M, once that code showed that its network differs from ours. Item N's rule, fixed before its runs, set the gap to the original aside, stating that the original's network could not be inspected; we later read the code the original cites (deviation log, 2026-12-16 00:39). Four wider-network runs (item N's design at $\alpha{=}0.05$ over seeds 0--2, plus one bridge run at $\alpha{=}0$) were designed and logged on 2026-12-16 and cancelled before any started, because no PyTorch environment was available to us before submission (deviation log, 2026-12-16 22:18 and 22:34).

\begin{table}[h]
\centering
\footnotesize
\setlength{\tabcolsep}{3pt}\begin{tabular}{p{0.12\textwidth}p{0.14\textwidth}p{0.09\textwidth}p{0.18\textwidth}p{0.16\textwidth}p{0.15\textwidth}}
\toprule
Family & Rule fixed & Deposited & Runs & Results first seen & Note \\
\midrule
Core protocol (verdict rules) & 2026-11-05 (locked) & v1, 2026-11-14 & 2026-11-10 to 11-11 (37 runs) & 2026-11-10 12:01 (first A1 baseline run); 14:45 (Checkpoint 1: five of the six A1 $\alpha{=}0$ runs; the last kept rerun about 15:09); 20:49 (C1 contrast) & Deposit came after the core results (\S 3.1) \\
Amendment 1 (AlexNet optimiser) & 2026-11-10 20:49 & v1 decision log & From 2026-11-10 (A2r, Phase~B students) & 2026-11-10 21:55 & Before any affected run \\
Amendment 2 (cross-fitted scaling) & 2026-11-10 20:49 & v1 decision log & Analysis of existing runs & 2026-11-10 & After the as-specified fit was found invalid, with A1 results in hand; the cross-fit results are in the same decision-log entry \\
Extensions E1--E5 & 2026-11-10 & v1 decision log & 2026-11-11 to 11-12 (E5 and two E4-C runs on 11-12) & From 2026-11-11 & Before any of their runs; exploratory \\
Extensions E6--E10 & E6: 2026-11-10 22:41; E7--E10 later & E6 in the v1 decision log; E7--E10 in the deviation log only & 2026-11-11 to 11-13 & 2026-11-11 (E6 $\alpha{=}0$) to 11-13 & Each logged before its runs; exploratory \\
Items A, F & 2026-11-18, before their runs & v2, 2026-11-18 19:54 & Exec.~1 on 11-18; of record: A from exec.~2 (11-19), F from exec.~3 (11-20) & 2026-11-18 (exec.~1), before the deposit & Analysed before the deposit, under texts fixed before their runs \\
Items B, C, E, G, H & 2026-11-18 & v2, 2026-11-18 19:54 & Of record: exec.~3, 11-19 23:57 to 11-20 18:25 (exec.~1 and 2 lost) & B on 11-18 (exec.~1), seen only after the deposit, by our own statement of 2026-12-16 (deviation log, 2026-12-17 00:06 and 01:12; that execution's records are lost); some item E students before the deposit (deposit text); C, E, H on 11-19 (exec.~2); of record: per-run results from 11-20 00:31; analysed 11-20: B 14:39, E 14:41, C 14:41, H 14:43, G 18:25 & Rules fixed before the runs of record; earlier outcomes used only as discrepancy checks \\
Item D (ten-seed test) & Five-seed framing 2026-11-10 22:41; ten-seed spec 2026-11-18 & v2, 2026-11-18 19:54 & Exec.~3, 2026-11-20 & $\alpha{=}0$ seeds 5--9: exec.~1, before the deposit (item F's pool, deposit text); ten-seed test 2026-11-20 18:23 & Computed once, at ten seeds \\
Items I, J (Amendment 3) & 2026-11-21 to 11-25 & v3, 2026-11-25 22:10 & From 2026-11-25 22:22 to 11-26 & Item I per-run results from about 22:44 on 2026-11-25 (while monitoring); J1's $\alpha{=}0.1$ results 2026-11-26 08:29, before item J was complete; analyses 2026-11-26 01:31 (I) and 18:47 (J) & Deposited before the first run \\
Mutual-information arm & 2026-11-09, with a drop gate & v1 decision log & Never run & -- & Skipped under its gate on 2026-11-10, before any result \\
Items K, L, M; DIAG-50K at $\alpha{=}0.1$, seeds 1--2 & 2026-12-01 01:11 (M revised 01:21, before its affected runs) & Not deposited; deviation log & 2026-12-01 01:12 to 15:47 (65 runs) & 2026-12-01 02:33 & Before any of their runs; exploratory \\
Item N & 2026-12-01 23:10 & Not deposited; deviation log & 2026-12-01 23:12 to 2026-12-02 03:24 (6 runs) & 2026-12-02 01:16 & Rules before any run; the stage strides were an assumption, logged before any result and confirmed afterwards from the prior replication's code; a float guard on the thresholds added after the results, findings unchanged; exploratory \\
Analyses on saved logits (estimators, reliability diagrams, floored line) & Run 2026-12-01 01:03--01:05; logged 23:40 & Not deposited & Existing package runs & 2026-12-01 01:03 & Floored line chosen after item J's results; exploratory \\
$\gamma$-curve quadratic check (\S 4.3) & Computed 2026-12-15; logged 2026-12-16 00:39 & Not deposited & Existing runs & 2026-12-15 & Post hoc, after item I's analysis; describes, does not test \\
Descriptive summaries: counts, rank correlation, the $0.06$ split and its out-of-fit tally, the C2 95\% interval and the between-study comparison (\S 4.2, \S 5.2) & Computed 2026-12-15 to 2026-12-17; logged 2026-12-16 15:50 and 23:49, corrected 2026-12-17 00:06 and 01:12 & Not deposited & Manifest & 2026-12-15 & Post hoc, descriptive; an earlier draft's $\rho$ withdrawn \\
Temperature scaling on item D's logits (\S 5.2) & Logged 2026-12-16 00:36, before computing & Not deposited & Item D's released logits & 2026-12-16 (result logged 15:38) & Post hoc; run by one of us from the released package; both stop rules passed; exploratory \\
\bottomrule
\end{tabular}
\caption{When each run family's rule was fixed, when it was deposited (v1--v3 are versions of one deposit record; identifiers withheld for review), when it ran, and when its results were first seen, from the deposited texts and the deviation log. Times are Pacific. ``Exec.'' numbers the three executions of the A--H package (described above).}
\label{tab:prov}
\end{table}

\section{Exploratory runs and analyses}
\label{app:explor}
Apart from our baseline and item A's rows in Table~\ref{tab:anchor}, which come from registered runs, none of the results in this appendix was pre-registered. Each design and rule was written into the deviation log before its runs (item M's revision came after its first run had started, Appendix~\ref{app:prov}); the analyses on saved logits were run first and logged afterwards (Table~\ref{tab:prov}). No registered verdict or outcome word depends on them.

\begin{table}[h]
\centering
\small
\begin{tabular}{lcccc}
\toprule
Estimator (item D, seeds 5--9) & $\alpha{=}0$ & $\alpha{=}0.05$ & $\alpha{=}0.1$ & $\Delta$ ($0.05 - 0$), 95\% CI \\
\midrule
Plug-in ECE-15 & $0.1955$ & $0.0548$ & $0.0186$ & $-0.141$ $[-0.153, -0.129]$ \\
Plug-in minus Monte Carlo floor & $0.1883$ & $0.0443$ & $0.0073$ & $-0.144$ $[-0.156, -0.132]$ \\
Debiased $\ell_2$ (Kumar et al.) & $0.2334$ & $0.0601$ & $0.0164$ & $-0.173$ $[-0.183, -0.163]$ \\
\bottomrule
\end{tabular}
\caption{C1 under three calibration estimators. Floors: $0.0072$, $0.0105$, $0.0112$. The debiased estimator uses 15 equal-mass bins and is reported as the square root of the debiased squared error, clipped at zero. Intervals are 95\% t-intervals over the five seeds; differences are computed from unrounded values.}
\label{tab:estimators}
\end{table}

\begin{table}[h]
\centering
\small
\begin{tabular}{lcc}
\toprule
Anchor-gap run (A1 specification, $\alpha{=}0$) & Seeds & Top-1 \\
\midrule
Our baseline & 0--2 & $68.09 \pm 0.34$ \\
Our baseline, seed 0 (kept rerun) & 0 & $68.24$ \\
Clip 3.0 / TensorFlow-style weight decay (diagnostics) & 0 & $67.62$ / $65.93$ \\
Zero-padding shortcuts / TF BatchNorm / TF initialisation (item A) & 0 & $68.37$ / $68.11$ / $67.31$ \\
No clipping (item M) & 0 & $68.01$ \\
Prior replication's normalisation / split / both (item M) & 0 & $68.51$ / $67.96$ / $67.16$ \\
Prior replication's network (item N) & 0--2 & $71.31 \pm 0.08$ \\
Prior replication, as reported & 1 run & $71.61$ \\
\bottomrule
\end{tabular}
\caption{The anchor-gap runs. Runs on the prior replication's split are scored on its held-out images, the rest, item N included, on ours. The advance bar is $70.1$.}
\label{tab:anchor}
\end{table}

\begin{figure}[h]
\centering
\includegraphics[width=\textwidth]{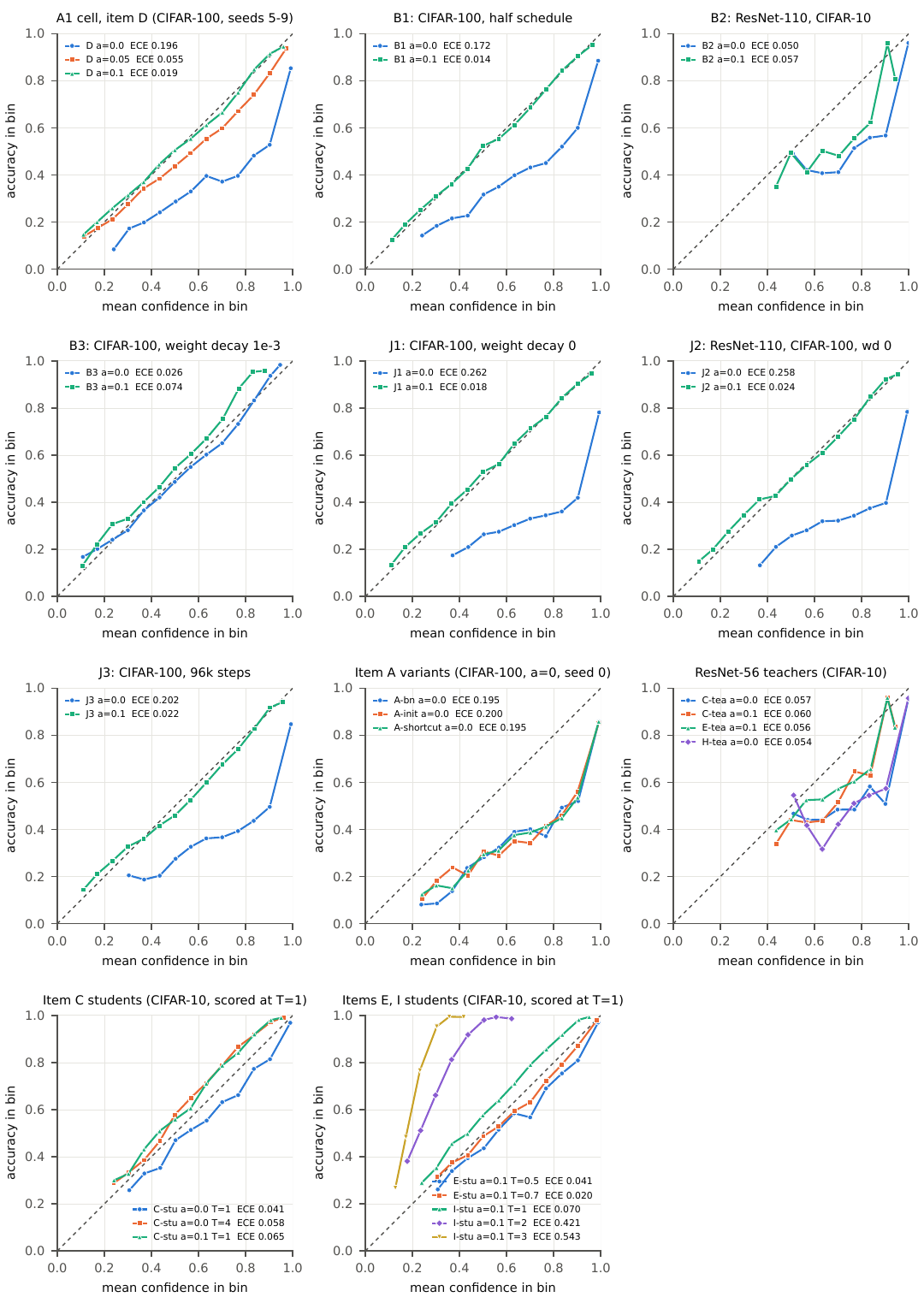}
\caption{Pooled reliability diagrams for the 30 conditions of the registered packages (items A--E and H--J; items F and G have no runs of their own). Each line pools a condition's seeds; bins with fewer than 30 predictions per seed are not drawn; legends give each condition's seed-mean ECE-15. Students are scored at $T{=}1$. All 83 package runs reproduce their reported ECE-15 from their logits to all six reported decimals.}
\label{fig:reliability-all}
\end{figure}

\paragraph{A floored calibration line.} After seeing item J's results, we also scored a floored variant of the line, $\max(\text{line},\, 0.011 - \mathrm{ECE}_{\text{baseline}})$, which keeps the predicted smoothed ECE from falling below the estimator floor of Appendix~B. It changes nothing below a baseline of about $0.22$, so items B, L and N score the same under it. On item J it passes all three cells, with mean absolute error $0.0082$ against $0.0158$ for the line and $0.0279$ for the rival. Under corruption it does not help: on item G's points with baseline at most $0.26$ its mean absolute error is $0.0761$, against the rival's $0.0555$. Because the floor was added after item J's results were known, this describes those cells; it is not a test.

\section{Where each claim can be checked}
\label{app:evidence}
Table~\ref{tab:evidence} gives, for each headline claim, the record in the supplement that holds it and how to check it. Deposits v1, v2 and v3 are the supplement files \texttt{PROTOCOL.md}, \texttt{AMENDMENTS-DEPOSIT-2026-11-18.md} and \texttt{AMENDMENT-2026-11-21-IJ.md}. ``Item X package'' is \texttt{packages/P1\_itemX\_*.tar.gz}, whose \texttt{findings/} folder holds that item's results (item S has no runs of its own: its package holds the analyses on saved logits listed in \S 3.3, with outputs in \texttt{strengthen\_out/} and \texttt{figures/}). Manifest rows count only with status \texttt{ok} or \texttt{OUT-OF-ANCHOR-KEPT-FLAGGED}. Deviation-log entries are cited by their timestamps.

\begin{table}[h]
\centering
\scriptsize
\begin{tabular}{p{0.25\textwidth}p{0.11\textwidth}p{0.30\textwidth}p{0.24\textwidth}}
\toprule
Claim (section) & Status & Record & How to check \\
\midrule
Lock 2026-11-05; deposits 2026-11-14, 2026-11-18, 2026-11-25 (\S 3.1, Appendix~\ref{app:prov}) & -- & v1 header, \S 4 rules and \S 6 log; v2; v3; \texttt{deviations.md} & Deposit timestamps are withheld for review; the copies differ from the deposits only by marked redactions \\
C1: $\Delta$ECE $-0.1420$ [$-0.1466$, $-0.1359$], 3 of 3 seeds (\S 4.1) & Registered & \texttt{manifest.csv}: A1, $\alpha \in \{0, 0.05\}$, seeds 0--2, \texttt{ece15}; interval in v1 \S 6 (2026-11-10 20:49 PT); \texttt{FINAL\_REPORT.tmpl.md} \S 2 & Means and per-seed deltas from the manifest; the interval needs the core logits, which were not kept \\
C1 under three estimators (\S 4.1, Table~\ref{tab:estimators}) & Exploratory & Item S package, \texttt{strengthen\_out/strengthen.json} (\texttt{c1}); log 2026-12-01 23:40 & Re-score item D's logits with the item S package's \texttt{strengthen.py} \\
C2, ResNet-56, ten seeds: $-0.07$ [$-0.36$, $+0.22$], $+0.135$ [$-0.17$, $+0.44$] (90\%; the registered output prints $+0.13$, a floating-point rounding of $0.135$); $+0.135$ with 95\% Welch interval $[-0.23, +0.50]$ and the between-study comparison (abstract, \S 4.2) & Registered (v2, item D); the 95\% interval and between-study comparison post hoc & \texttt{manifest.csv}: A1 (seeds 0--2), E1 (3--4), P1D (5--9), \texttt{top1}; item D package; log 2026-12-16 23:49 & Welch TOST at $\pm 0.6$ on the ten per-seed values; \texttt{analysis\_manuscript\_summaries.py} (section 5) \\
C2, AlexNet: $+1.89$ [$1.51$, $2.28$]; five seeds $+1.62$; full schedule $+1.34$ [$0.94$, $1.75$] (\S 4.2) & Registered (A2r); extensions & \texttt{manifest.csv}: A2r, E4-A2, E10-AL, \texttt{top1}; v1 \S 6 (2026-11-10 20:49 PT); log 2026-11-13 14:18 & Means and paired deltas from the manifest; intervals as recorded \\
50k diagnostic $+0.66$ / $+0.68$; wider network $+0.83$ (\S 4.2, \S 5.1) & Diagnostic; exploratory & \texttt{manifest.csv}: EXPLORATORY-DIAGNOSTIC (\texttt{full50k} rows, test set) and P1N; item 50KB and item N packages & Paired per-seed deltas of \texttt{top1} \\
C3: $85.67 \geq 85.55 \geq 85.43$ (\S 4.3) & Registered & \texttt{manifest.csv}: B-stu (teacher $\alpha{=}0$, $T{=}4$; teacher $\alpha{=}0.1$, $T{=}1$) and A2r $\alpha{=}0.1$ (direct LS), \texttt{top1}; verdict history in v1 \S 6 and log 2026-11-12 10:38, 2026-12-15 22:29 and 2026-12-16 15:06 & Three-seed means \\
C3 with more teacher seeds (\S 4.3) & Registered (item C); exploratory (item K) & Item C and item K packages; \texttt{manifest.csv}: P1C-*, P1K-* & Paired per-seed values \\
Anchor-gap runs (\S 5.1, Table~\ref{tab:anchor}) & Diagnostic; registered (item A); exploratory (M, N) & \texttt{manifest.csv}: EXPLORATORY-DIAGNOSTIC (clip 3.0, weight decay), P1A-*, P1M-*, P1N; item A, M, N packages; advance bar in v2 & \texttt{top1} per run; the original's network is read from the code it cites (\S 5.1; log 2026-12-16 00:39) \\
Calibration line: item B confirmed (3 of 3 cells); item J line favoured (MAE $0.0158$ vs $0.0279$); nine clean cells pass 6 vs 3, MAE $0.0132$ vs $0.0220$, and their two groups of smoothed ECE, post hoc (\S 5.2) & Line in v2 (item B), rival in v2 (item G), decision rules in v3 (item J); L, N exploratory & v2, v3; \texttt{manifest.csv}: P1B1--3, P1J1--3, P1L1--2, P1N, \texttt{ece15}; item B, J, L, N packages & Observed $\Delta$ECE per cell from seed means; predictions from the deposited line and rival \\
Corruption (\S 5.2) & Registered (v2, item G) & Item G package (with logits, about 8.2\,GB); \texttt{reports/ADDENDA\_v008.md}, item G section & Per-corruption values in the addenda; re-score the package's logits \\
Smoothed ECE $0.014$ to $0.074$, unsmoothed $0.026$ to $0.262$; raised in all four configurations below $0.06$ and lowered in all ten above, to $0.014$ to $0.060$ (two of two and eight of eight without the line's four fitting cells; abstract, \S 5.2) & Mixed; descriptive, post hoc & \texttt{manifest.csv}, \texttt{ece15} & Seed means per configuration (phases that share a specification pooled: Phase~C with E4-C and the distillation teachers; A2r with E4-A2 and item K's direct-smoothing runs), distillation students excluded: 14 at $\alpha{=}0.1$, 24 at $\alpha{=}0$; \texttt{analysis\_manuscript\_summaries.py} (sections 3 and 4); logs 2026-12-16 15:50 and 23:49, 2026-12-17 00:06 and 01:12 \\
Smoothing alone vs temperature scaling alone (abstract, \S 4.5, \S 5.2) & Core: post hoc, logged; item D: post hoc, specified before computing & Core: log 2026-11-13 08:51; \texttt{analysis\_post.py} (\texttt{excess}), \texttt{analysis\_d1d2.py}. Item D: log 2026-12-16 00:36 (method, gate, stop rules) and 15:38 (output; also \texttt{m6\_out.md}); \texttt{analysis\_m6\_ts\_itemD.py}; item D package & Core: recorded values only (the core logits were not kept). Item D: run \texttt{analysis\_m6\_ts\_itemD.py} on the item D package with the official CIFAR-100 training labels; it first reproduces every item D run's manifest top-1, ECE-15 and NLL \\
$\gamma$-curve readings (\S 4.3, Figure~\ref{fig:gamma}) & Registered (items E, I); quadratic check post hoc & \texttt{runs/*/gamma.json}; \texttt{manifest.csv}: B-stu, E3-stu, P1E-stu, P1I-stu; item E and item I packages; log 2026-12-16 00:39; \texttt{analysis\_manuscript\_summaries.py} (log 2026-12-16 15:50) & Linear interpolation as deposited; quadratic residuals as logged \\
Reliability diagrams (Appendix~H, Figure~\ref{fig:reliability-all}) & Registered packages' logits & Item S package: \texttt{reliability\_all\_figure.py}, \texttt{figures/reliability\_gate.json} & Redraw from the packages' logits \\
Baseline-to-gain rank correlation (\S 4.2, \S 5.1) & Descriptive, post hoc & \texttt{manifest.csv}, \texttt{top1}: A1, E1 and P1D pooled, P1B1, P1B3, P1J1--3, P1L1, P1N, DIAG-50K; log 2026-12-16 15:50 & \texttt{analysis\_manuscript\_summaries.py} \\
Training fit (Appendix~D) & Core (A2r); extension (E10-AL) & \texttt{runs/*/curve.json} (last entry) and \texttt{manifest.csv} & Recomputes exactly \\
Phase~C temperature-scaling temperatures (\S 4.5) & Core & No surviving record; log 2026-11-13 08:51 gives only $\alpha{=}0$ + TS ECE per seed and $0.024$--$0.031$ for smoothed models with TS & Cannot be checked \\
Brier decomposition (Appendix~C) & Core and extensions, post hoc & Brier scores: \texttt{manifest.csv} (\texttt{brier}); CIFAR-100 reliability $0.0811 \rightarrow 0.0317$: log 2026-11-13 16:03; CIFAR-100 $\Delta$RES and AlexNet reliability and resolution differences: log 2026-11-13 16:30. No surviving record: the CIFAR-10 reliability minimum and the absolute AlexNet resolution values; the AlexNet $\alpha{=}0.1$ reliabilities are derived from the logged $\alpha{=}0$ means and differences & Logged values as recorded; the rest cannot be checked \\
E10-AL temperature scaling (Appendix~D) & Extension, post hoc & Log 2026-11-13 16:30 (per-seed ECE before and after scaling, fitted temperatures, contrasts) & Means and sd from the logged per-seed values \\
Non-top-class entropy and classwise ECE minima (Appendix~E, \S 5.2) & Core, post hoc & No surviving record & Cannot be checked \\
Core histogram-matched floor $\approx 0.0073$ (\S 4.5, Appendix~B) & Core, post hoc & No surviving record; item D's seeds give $0.0072$ (item S package, \texttt{strengthen.json}) & Cannot be checked for the core runs \\
\bottomrule
\end{tabular}
\caption{Where each headline claim is recorded in the supplement and how to check it. MAE: mean absolute error of the predicted $\Delta$ECE.}
\label{tab:evidence}
\end{table}

\end{document}